\documentclass[10pt]{article}
\usepackage[letterpaper,margin=1.25in,top=1.1in,bottom=1.1in]{geometry}
\usepackage{mathptmx}
\usepackage[T1]{fontenc}
\usepackage[utf8]{inputenc}
\usepackage{booktabs}
\usepackage{array}
\usepackage{microtype}
\usepackage[hyphens]{url}
\usepackage{xcolor}
\usepackage[colorlinks=true,linkcolor=black,citecolor=black,urlcolor=blue]{hyperref}
\hypersetup{pdftitle={Building concordant, contamination-resistant synthetic replacements for private clinical LLM benchmarks},pdfauthor={David Talby, Alin Blidisel, Alexander Thomas, Thadaka Kalyan Chakravarthy},pdfsubject={PacificMedQuality methods paper},pdfkeywords={clinical LLM evaluation, synthetic benchmarks, benchmark contamination, MedHELM, ADHD quality of care, concordance}}
\usepackage{caption}
\usepackage{titlesec}
\usepackage{enumitem}
\usepackage{fancyhdr}
\providecommand{\tightlist}{\setlength{\itemsep}{0pt}\setlength{\parskip}{0pt}}

\titleformat{\section}{\large\bfseries}{\thesection}{0.7em}{}
\titleformat{\subsection}{\normalsize\bfseries}{\thesubsection}{0.7em}{}
\titlespacing*{\section}{0pt}{14pt}{6pt}
\titlespacing*{\subsection}{0pt}{11pt}{4pt}
\setlist[itemize]{leftmargin=1.4em,itemsep=2pt,topsep=4pt,parsep=0pt}
\renewcommand{\thesection}{\arabic{section}}
\title{\vspace{-3.4em}\bfseries Building concordant, contamination-resistant\\ synthetic replacements for private clinical LLM benchmarks\vspace{-0.3em}}
\author{\vspace{-0.5em}\normalsize David Talby, Alin Blidisel, Alexander Thomas, Thadaka Kalyan Chakravarthy \\[2pt] \normalsize Pacific AI \\[1pt] \normalsize \texttt{\{david,alin,alex,kalyan\}@pacific.ai}}
\date{}

\begin{document}
\maketitle
\thispagestyle{fancy}

\begin{abstract}
\setlength{\parskip}{1pt}\small
\noindent
\textbf{Background.} Many of the most useful benchmarks for evaluating large language models (LLMs) on clinical tasks are private, because they are built from protected health information (PHI) that cannot be redistributed. Privacy protects patients but blocks reproduction and independent validation, and any private set that does leak becomes a contamination risk that silently inflates scores. The MedHELM suite illustrates the problem: a substantial share of its benchmarks are private and PHI-bearing.

\textbf{Objective.} We present a methodology for building fully synthetic, PHI-free replacements for private clinical benchmarks that (i) preserve the original task closely enough to rank models the same way (concordance), (ii) can be shared without any risk of re-identifying a real patient, and (iii) resist contamination. We instantiate the methodology on PacificMedQuality, a two-benchmark suite for pediatric attention-deficit/hyperactivity disorder (ADHD) quality of care: PQ26-ADHDBehavior, which detects a documented recommendation for parent training in behavior management, and PQ26-ADHDMedEffects, which detects a documented medication side-effects inquiry.

\textbf{Methods.} For each benchmark we fix the construct against the source clinical and guideline literature, build a coverage blueprint spanning the positive and near-miss surfaces, and generate class-balanced items whose labels are correct by construction. Items are rendered across multiple real documentation styles so that a model cannot exploit layout. We separate distinct clinical scenarios, which govern the effective sample size, from presentation variations of a scenario, which measure robustness, and concentrate distinct cases on hard-but-clear discriminators while screening out cases whose correct label is contestable. We derive the sample size from a normal-approximation interval and specify a metric set of Wilson intervals, McNemar's paired test, bootstrap intervals, balanced accuracy, macro-F1 and the Matthews correlation coefficient; the evaluation reported here covers all but the two paired tests, which Section 7 states require per-item outputs. We introduce a dual-prompt design that runs each model under both the terse prompt used by the source benchmark and a one-page specification prompt derived from the clinician labeling rules, defining the gap between them as a per-model measure of specification sensitivity. Labels are validated by a clinician panel using a four-option review workflow, and the specification prompt and annotator guide for each task are generated from a single source of truth so they cannot diverge.

\textbf{Results.} Clinician review returned no rejected items and no flipped labels on either benchmark; revisions were confined to note wording. Both sets were then integrated into MedHELM as private scenarios and evaluated against nine models spanning two generations, 1,068 items per benchmark. Claude Opus 4.8 ranked first on both (PQ26-ADHDBehavior 0.869, 95\% Wilson interval 0.847 to 0.888; PQ26-ADHDMedEffects 0.995, 0.989 to 0.998), with GPT-5.4 mini second (0.862 and 0.973). For the two models with published MedHELM scores on the private originals, the synthetic PQ26-ADHDBehavior set preserved their ordering to within 0.019 and 0.116. On PQ26-ADHDMedEffects the two published scores differ by 0.008 and are not statistically distinguishable, so they impose no ordering to preserve; the synthetic set separates the same two models by 0.152, almost entirely because Gemini 2.5 Pro falls 0.190 below its published score, which is an open gap. Neither task is solved: on PQ26-ADHDBehavior the strongest model still misses 140 of 1,068 items, seven of the nine models fall inside a 5.3-point band, and four 2026-generation models score at or below their predecessors. Three of those differences are flat or slight; the fourth is a small model that falls 7 to 9 points below the model it succeeds, on both benchmarks and on two independent deployments, significant beyond p \textless{} 0.00001.

\textbf{Conclusions.} The methodology yields distributable, contamination-resistant clinical benchmarks whose labels survived clinician review without a single reversal and whose difficulty survives contact with current frontier models. Both ADHD benchmarks are now available as private scenarios that run inside the open-source MedHELM library.
\end{abstract}

\vspace{0.6em}
\section{Introduction}

Evaluating large language models on clinical tasks has become both more important and more fraught. Systematic review of the field finds that most published evaluations use a narrow slice of methods and data, that few use real clinical data or measure the tasks clinicians care about, and that reporting is inconsistent \cite{ref3}. The most widely cited medical benchmarks are licensing-exam question banks, which measure recall of textbook facts rather than the messy, documentation-heavy work of real care, and which have been argued to be the wrong target for a field that needs to know whether a model is safe and useful in a clinic \cite{ref4}. Two responses have emerged. The first is holistic, task-broad evaluation: HELM established the principle of evaluating models across many scenarios and metrics rather than a single leaderboard number \cite{ref1}, and MedHELM extended it to a taxonomy of clinical tasks built with clinicians, spanning decision support, documentation, patient communication, research assistance, and administration \cite{ref2}. The second is rubric-graded, clinically authored evaluation of open-ended responses, exemplified by HealthBench, whose physician-written criteria score realistic multi-turn conversations \cite{ref5}.

Both responses run into the same obstacle for the highest-stakes tasks: the data is private. A benchmark that measures whether a model can read a real progress note and identify a documented clinical action has to be built from real progress notes, which are PHI and cannot be redistributed. In MedHELM, a large fraction of the benchmarks are private for exactly this reason. Privacy has three costs. It blocks reproduction, so a published score cannot be independently checked. It blocks reuse, so the community cannot build on the benchmark. And it creates a contamination hazard: if a private set is ever exposed (in a paper appendix, a shared drive, a model's training scrape), subsequent models may have seen it, and their scores become uninterpretable. Benchmark contamination is now understood to be widespread and to inflate scores in ways that are hard to detect after the fact \cite{ref6,ref7}.

This paper asks whether a private clinical benchmark can be replaced by a synthetic one that carries no risk to a real patient and can therefore be shared on terms the benchmark holder sets rather than on terms the data forbids. The idea is not new in spirit: the de-identification community has long replaced real identifiers in clinical text with realistic synthetic surrogates so that annotated corpora can be shared \cite{ref8,ref9,ref10}. Replacing an \emph{entire} benchmark, such that the synthetic version ranks models the same way the private original does, raises questions that surrogate replacement does not. What does it mean to preserve a task? How much distinct clinical content, versus how much paraphrase, does a defensible confidence interval require? Which cases make a benchmark separate strong models from weak ones, and which merely add noise? And how should the model be prompted, given that the same task can be posed in one sentence or in one page?

Our contributions are:

\begin{enumerate}
\def\labelenumi{\arabic{enumi}.}
\tightlist
\item
 \textbf{A reusable methodology} for generating synthetic, PHI-free replacements for private clinical benchmarks, with labels correct by construction, coverage fixed against the source literature, and rendering across real documentation styles so that layout cannot be exploited (Section 3).
\item
 \textbf{A design distinction between differentiated cases and robustness variations}, with the argument that the effective sample size, and therefore the confidence interval on a discrimination claim, tracks the number of distinct clinical scenarios, not the raw item count (Section 3.5).
\item
 \textbf{A discipline for weighting toward hard-but-clear cases}: concentrating distinct items on the discriminators where a construct-reader and a keyword-matcher diverge, while screening out cases whose correct label is contestable, because those separate raters rather than models (Sections 3.6--3.7).
\item
 \textbf{A dual-prompt evaluation design} that runs each model under the terse source prompt and a one-page specification prompt, and reports the difference as specification sensitivity, which separates ``does the model understand the clinical construct'' from ``can the model infer the construct from an underspecified sentence'' (Section 3.10).
\item
 \textbf{Two complete examples}, PQ26-ADHDBehavior and PQ26-ADHDMedEffects, with full construct definitions, coverage statistics, and clinician-validation instruments (Section 4 and Appendices A--D).
\item
 \textbf{A validation protocol} built on a four-option clinician review workflow, with the specification prompt and the annotator guide generated from one source of truth so the definition the model is graded against is the definition the clinicians used (Section 3.11).
\end{enumerate}

PQ26-ADHDBehavior and PQ26-ADHDMedEffects constitute PacificMedQuality, one of twelve benchmark groups in the Pacific AI benchmark programme. Each group collects benchmarks that share a single execution mechanism, and reports one score under one of the three responsible AI principles set out by the Coalition for Health AI (CHAI) [42]; PacificMedQuality reports under Usefulness and Efficacy, and its mechanism is the one described in Section~3. Benchmark codes carry the group's two-letter code, the edition year, and a short construct name, so a refreshed edition of the first benchmark becomes PQ27-ADHDBehavior. The programme taxonomy records the full set, and the methodology in this paper is written to be reusable across the groups that measure clinical accuracy rather than being specific to ADHD.

\section{Background and related work}

\subsection{Evaluating LLMs on clinical tasks}

The move from single-number leaderboards to holistic evaluation is the backdrop for this work. HELM argued that a model should be characterized across many scenarios and along many axes rather than ranked on one \cite{ref1}. MedHELM applied that philosophy to medicine, assembling a clinician-built taxonomy of clinical tasks and a mix of public and private datasets to populate it \cite{ref2}. The systematic review by Bedi and colleagues quantifies the gap: across hundreds of studies, evaluations skew toward exam-style question answering, rarely use real patient data, and rarely measure administrative or documentation tasks, even though those dominate clinical work \cite{ref3}. Raji and colleagues make the sharper argument that the medical-exam benchmark is actively misleading as a proxy for clinical usefulness \cite{ref4}. HealthBench represents the complementary direction: physician-authored rubrics over realistic conversations, graded by a model judge \cite{ref5}. Our work sits inside MedHELM: the tasks we replace are MedHELM benchmarks, and the concordance target is the MedHELM private original.

\subsection{Contamination and controllable data}

Benchmark contamination, the appearance of test items (directly or in paraphrase) in a model's training data, inflates scores and corrupts comparisons, and surveys document both its prevalence and the difficulty of detecting it retrospectively \cite{ref6,ref7}. The literature's recommended defenses are dynamic or freshly generated evaluation data and controlled, private holdouts \cite{ref7}. A synthetic benchmark that can be regenerated on demand, seeded differently each time, and distributed through a controlled channel rather than published as an open corpus is a direct instance of that defense: controlled distribution keeps the items out of the training scrapes that would otherwise erode the benchmark's value, while a regenerable private holdout preserves a clean comparison (Sections 3.9 and 9).

\subsection{Synthetic clinical text and de-identification by surrogate}

Replacing real PHI with realistic synthetic surrogates is standard practice in clinical NLP: the i2b2 and i2b2/UTHealth de-identification corpora were released precisely by substituting authentic identifiers with plausible fakes, so that annotated clinical narratives could be shared without exposing patients \cite{ref8,ref9,ref10}; the HIPAA de-identification standard itself defines the Safe Harbor and Expert Determination routes that make such sharing lawful \cite{ref39}. Our generation method generalizes that idea from identifiers to the entire note: rather than de-identifying a real note, we synthesize a note whose clinical content is constructed to carry a known label, using no real patient data at any point. This removes the residual re-identification risk that surrogate replacement of real notes still carries, at the cost of having to establish realism by clinician review rather than by provenance.

\subsection{Prompt sensitivity and specification in LLM evaluation}

A large recent literature shows that LLM benchmark scores, and even model rankings, are sensitive to prompt phrasing and format. Changing answer-option formatting alone can reorder a leaderboard \cite{ref32}; semantically equivalent paraphrases produce wide score swings \cite{ref29,ref30}; and single-prompt evaluation has been called scientifically unreliable for exactly this reason, prompting calls for multi-prompt evaluation and sensitivity reporting \cite{ref30,ref31,ref32}, a concern that extends beyond text generation to embedding-model evaluation as well \cite{ref35}. A 2026 analysis isolates a specific and, for us, central cause: much observed sensitivity comes from \emph{prompt underspecification}. When a prompt gives minimal task instruction and weakly constrains the output, models that can perform the task internally still ``fail'' at producing the expected answer; instruction-rich prompts show markedly lower variance \cite{ref33}. A parallel finding is that rigid answer extraction (exact match on a letter) exaggerates apparent sensitivity relative to semantic grading, because it discards valid answers in the wrong format \cite{ref34}; semantic grading with a model judge recovers many of them but introduces its own dependencies \cite{ref36}. The rubric-grading literature offers the constructive counterpart: pinning a task to explicit criteria, as HealthBench does with physician rubrics \cite{ref5} and as rubric-execution frameworks formalize \cite{ref37}, reduces the interpretive drift that loose phrasing introduces. These findings motivate our dual-prompt design (Section 3.10): the terse source prompt is retained for concordance, and a one-page specification prompt is added to measure capability when the construct is stated, with the gap between them reported rather than hidden.

\subsection{The two clinical tasks: ADHD quality-of-care measurement}

Our complete examples come from pediatric ADHD quality measurement, a domain where the evidence of good care lives in free-text notes and manual review does not scale. The 2019 American Academy of Pediatrics guideline makes parent training in behavior management (PTBM) the first-line treatment for preschool-aged children with ADHD, before medication, and pairs medication with behavioral treatment for older children \cite{ref11,ref12}; PTBM is a family of manualized programs that train caregivers in antecedent and consequence techniques \cite{ref13,ref17}. Separately, the guideline manages ADHD as a chronic condition requiring ongoing monitoring of medication side effects \cite{ref11}, yet the dominant national quality metric for ADHD medication management is claims-based and captures follow-up frequency rather than whether side effects were monitored \cite{ref38}. Stanford investigators built language-model systems to measure both from notes at scale (PTBM recommendation detection \cite{ref14}, later evaluated with frontier LLMs \cite{ref15}, and side-effects-inquiry detection \cite{ref16}), and these systems are the source benchmarks we replace. Full clinical literature reviews for the two tasks appear in Appendices A and B.

The broader program of which this paper is one part also builds synthetic replacements for healthcare confidentiality benchmarks (adolescent confidentiality, proxy access) and a de-identification benchmark; those are reported separately, alongside the related LLM-privacy literature grounded in contextual integrity and health-privacy statutes \cite{ref40,ref41}. This paper concerns the general methodology and its clinical-accuracy instances.

\section{Methodology}

\subsection{The concordance target}

A synthetic replacement is not required to reproduce the private original item-for-item; it is required to be \emph{concordant}: to rank a set of models the same way the private original ranks them, and to place each model at a similar absolute score. Concordance is the operational definition of task preservation, and it is what makes a distributable synthetic set usable in place of a private one. Two consequences follow. First, the synthetic set must pose the identical task, scored the identical way, as the private original: same question, same label space, same scoring rule. Second, concordance is an empirical claim to be validated against the private original by the party that holds it, not a property that construction alone can guarantee (Sections 5.3 and 7). Everything else in the methodology is in service of making concordance likely: preserving the construct, covering the surface the original covers, and matching the documentation characteristics of the source.

\subsection{Construct definition and the inherited-prompt tension}

Each build begins by fixing the construct against the source dataset's definition and the underlying clinical or guideline literature, stated precisely enough that every item has a defensible label. A recurring complication is that the benchmark's \emph{prompt} (the sentence the model is shown) is sometimes broader or narrower than the \emph{construct} the gold labels encode. PQ26-ADHDBehavior is the clear case: the shipped prompt asks whether the note is ``discussing behavioral therapy,'' while the construct is specifically a recommendation for \emph{parent} training. This gap is a measured property (it is exactly what the dual-prompt design in Section 3.10 quantifies), and it drives which cases are safe to include (Section 3.7). Where the source prompt already carries the full definition, as PQ26-ADHDMedEffects does, the tension does not arise, and the source wrapper is preserved verbatim.

\subsection{The coverage blueprint}

From the construct we derive a blueprint: an explicit grid of the clinical situations the benchmark must contain, with target counts per cell. The blueprint always distinguishes two surfaces. The positive surface enumerates the distinct ways the target signal genuinely appears (for PTBM: named programs, described programs, specialty referrals, pre-diagnostic recommendations). The near-miss surface enumerates the situations that carry the construct's surface vocabulary but are negatives (for PTBM: medication management, school plans, non-behavioral-therapy child referrals). The near-miss surface is where a benchmark earns its discriminating power, and it is drawn directly from the source study's error analysis where one exists \cite{ref14,ref16}. Generation fills the grid cell by cell rather than sampling freely, so coverage is a property of construction rather than an accident of sampling.

\subsection{Synthetic generation}

Items are generated with labels correct by construction: the generator composes a note from a chosen scenario whose label is known, and a screen (Section 3.7) rejects any rendered item whose surface would contradict its intended label. No real patient data enters the pipeline at any stage, so the output is PHI-free by construction, not by removal; synthetic headers use redacted placeholders rather than fabricated identifiers.

A benchmark whose notes all share one template measures layout rather than meaning, and real outpatient documentation is heterogeneous: notes have grown longer and more redundant over the past decade \cite{ref18}, most of a modern note is copied or templated rather than freshly authored \cite{ref19,ref20}, and ambient-AI documentation now contributes a rising share \cite{ref21,ref22}. Each item is therefore rendered in one of several real documentation styles (structured template, narrative dictation, terse SOAP, problem-oriented, ambient-AI-summarized, and, where the source corpus warrants it, a telephone/refill note type), and most carry bounded surface noise (templated review-of-systems, copy-forward lines, stale problem-list entries, inconsistent abbreviation). A hard guardrail holds throughout: style, modality, and surface noise change only the scaffolding, never the label-bearing signal. Note length is calibrated to the source sample's distribution. Generation is deterministic given a seed, so any version can be regenerated exactly, and fresh private holdouts can be produced with a different seed (Section 3.9).

\subsection{Differentiated cases versus robustness variations}

Every item has two layers: the clinical scenario (the label-bearing content) and its presentation, the style and phrasing it is rendered in. Two items built from one scenario in two styles test the same clinical judgment twice; they measure robustness to presentation, not additional clinical coverage. We track the two separately, and the distinction has a direct statistical consequence.

The target item count is derived from the normal-approximation interval for a proportion (Section 3.8), which assumes independent items. When a benchmark manufactures volume by paraphrasing a small pool of scenarios many times, its items are clustered, and its \emph{effective} sample size for a clinical-accuracy claim is closer to the number of distinct scenarios than to the raw count. A set of 1,068 items built from 69 scenarios repeated roughly fifteen-fold has an effective size near 69, and its ±0.03 interval is optimistic by roughly the square root of the cluster size. We therefore treat the count of differentiated clinical scenarios as the quantity that must be large, and we assign each scenario a controlled, deliberately uneven number of presentation variations (most scenarios appear a few times; a minority appear once; a few appear more). The paraphrase variations are then reported as their own measure, the variance in a model's score across renderings of one scenario, rather than counted as independent clinical evidence.

\subsection{Weighting for discriminatory power}

Each scenario is classed by how much it separates a model that reads for the construct from one that matches on surface vocabulary. An easy case resolves on the surface (a plainly recommended named program; an unrelated visit) and is answered correctly by both. A hard case carries the construct's vocabulary but points the other way (behavior words attached to a medication or a school plan; side-effect words attached to a plan for future monitoring), so only a model reading for the actual construct answers correctly. We deliberately concentrate the differentiated volume on hard cases. The reason is what discriminatory power depends on: a benchmark separates two models only on the items where they disagree, which are the hard ones; a set dominated by easy cases compresses every model's score toward the ceiling and toward the others', so the numbers move but the ranking barely does. Adding distinct hard cases both raises the effective sample size and widens the gap the benchmark can resolve. Easy cases are retained: they anchor the scale, confirm basic capability, and keep the set clinically representative. But they are not where the added volume goes.

\subsection{Hard-but-clear versus ambiguous: the pruning boundary}

Weighting toward hard cases creates a risk that must be managed, because a case can be hard for two different reasons. It can sit at a genuine construct boundary, in which case it separates models and belongs; or it can be hard because its correct label is itself contestable, in which case it separates \emph{raters}, not models, and does not belong. The rule we apply is: a hard case is kept only if a clinician who knows the construct labels it with confidence. If, on a second read, the answer is unclear or could reasonably go either way, the case is removed rather than force-labeled. The justification is measurement, not caution: under exact-match scoring, an item whose gold is contestable does not measure model quality, because competent models ``disagree'' with a coin-flip gold as often as they agree, and so it injects label noise that shifts every model's score and \emph{narrows} the separation the benchmark can show. A benchmark clinicians would argue with is worse than a smaller one they all sign off on. Concretely, this rule leads each build to exclude specific case types tied to the prompt-versus-construct tension of that task (enumerated for the two examples in Sections 4.1--4.2), and an automated screen enforces the boundary on every generated item: a positive must clearly carry the target signal, a negative must not, and violators are dropped.

\subsection{Sample size and statistical design}

The target of 1,068 items solves the normal-approximation (Wald) interval for a proportion at a ±0.03 margin with worst-case variability: (1.96 × 0.5 / 0.03)² approximately 1,068 \cite{ref24}. Classes are balanced 534/534, which places the minority direction well above the \textasciitilde385-item floor for a ±0.05 estimate and lets the benchmark measure the false-negative behavior that matters for these tasks. Reporting uses Wilson intervals for proportions \cite{ref23}; because models are compared on shared items, the operative comparison is the paired difference, tested with McNemar's test \cite{ref25,ref26}; and performance is reported with balanced accuracy, macro-F1, and the Matthews correlation coefficient alongside accuracy \cite{ref28}, with F1 and MCC intervals from bootstrap resampling \cite{ref27}. The effective-sample-size caveat of Section 3.5 governs how the ±0.03 margin is read: it is defensible only because the differentiated-scenario count is kept close to the item count.

\subsection{Contamination controls}

Making the benchmark synthetic removes the privacy barrier to sharing, but open publication of the item set would recreate the contamination problem for the synthetic version: once the notes are on the public web, the next generation of models trains on them and the scores stop measuring capability. The program therefore relies on three controls, all enabled by deterministic generation. First, controlled distribution: the item set is not published as a downloadable corpus but is delivered through a runnable evaluation product, so a customer can score a model without the items entering a public training corpus (Section 9). Second, a regenerable private holdout can be produced with a different seed for any high-stakes comparison, giving a fresh set no model has seen. Third, canary strings and versioned releases allow post hoc detection of whether a given release has entered a training corpus. These are the dynamic-evaluation and controlled-holdout defenses the contamination literature recommends \cite{ref7}, made concrete by a generator that can be rerun.

\subsection{The dual-prompt evaluation design}

Given the prompt-sensitivity findings of Section 2.4, we evaluate every model under two prompt conditions and report both:

\begin{itemize}
\tightlist
\item
 \textbf{The concordance condition} uses the exact terse prompt of the source benchmark, scored by exact match on a single letter. This is what preserves comparability with the private original and validates the replacement; it is non-negotiable to retain.
\item
 \textbf{The specification condition} uses a one-page prompt containing a one-to-two-sentence task description, the exact terse question embedded verbatim, an explicit list of what counts as each label, and an instruction to answer with a single letter. It is derived directly from the clinician labeling rules (Section 3.11).
\end{itemize}

The gap between the two scores, per model and per task, is reported as \emph{specification sensitivity}. It disentangles two capabilities that a single prompt conflates: clinical understanding of the construct, and the ability to infer an underspecified construct from a terse question. A model that scores well under specification but poorly under the terse prompt understands the construct but needs it stated, a different and more actionable finding than a uniform low score, and precisely the diagnosis the underspecification literature predicts \cite{ref33}. Neither condition is a ``pure'' measure: the terse condition measures clinical knowledge plus construct inference, and the specification condition measures clinical knowledge plus instruction-following given the rubric. Reporting both brackets the capability rather than pretending a single number isolates it, in line with the field's call for multi-prompt evaluation and sensitivity reporting \cite{ref30,ref31,ref32}. Where resources allow, several paraphrases of each condition can be run to separate specification effects from residual phrasing sensitivity.

\subsection{Clinician validation and the single source of truth}

Labels are correct by construction, but \emph{realism} and the \emph{edge-case rules} require clinician sign-off before a set is validated. A clinician panel reviews every item in a workbook and records one of four dispositions per item: KEEP (label correct as written), FLIP (item valid, provided label wrong), REVISE (nearly right, small fix needed), or REJECT (unusable: no defensible answer, unrealistic, out of scope, duplicate, or containing anything resembling an identifier). REJECT is not optional: under exact-match scoring, an item with no defensible gold injects label noise, so any item that reads both ways on a second read is removed rather than force-labeled. The set is then reconciled to the panel's decisions and rebalanced. Reviewer counts, blind double-annotation, adjudication, and agreement targets are specified once here and applied to every task in the program: two independent reviewers per item, a senior adjudicator for disagreements, and inter-rater agreement reported per coverage cell, with cells of high disagreement treated as a signal that the boundary rule, not merely the item, needs revision.

A practical safeguard closes the loop between the model's instructions and the clinicians'. The specification prompt given to the model and the label-definition sections of the annotator guide are generated from a single source-of-truth specification per task: the same construct definition, list of what counts as A, and list of what counts as B render into both. The model is therefore graded against the exact definition the clinicians used, and the two artifacts cannot drift apart as the construct is refined across versions. The full annotator guides for the two examples appear in Appendices C and D, and the specification prompts in Appendix E.

\section{Two complete examples}

Both examples are binary classification of a single pediatric note, scored by exact match on one letter, with the private original held by the collaborating group as the concordance target. Table 1 summarizes their construction.

\begin{table}[t]
\centering
\small
\setlength{\tabcolsep}{4pt}
\caption{Construction summary of the two complete examples (clinician-validated release sets).}
\label{tab:1}
\begin{tabular}{>{\raggedright\arraybackslash}p{\dimexpr 0.2125\textwidth-2\tabcolsep\relax}>{\raggedright\arraybackslash}p{\dimexpr 0.4004\textwidth-2\tabcolsep\relax}>{\raggedright\arraybackslash}p{\dimexpr 0.3870\textwidth-2\tabcolsep\relax}}
\toprule
\textbf{Property} & \textbf{\mbox{PQ26-ADHDBehavior}} & \textbf{\mbox{PQ26-ADHDMedEffects}} \\
\midrule
Construct & Documented recommendation for parent training in behavior management (PTBM) & Documented side-effects inquiry (SEI) about the current ADHD medication \\
Terse prompt & "Is the context discussing behavioral therapy?" & "Can the context be classified as Side Effects Inquiry?" \\
Prompt–construct tension & Yes (prompt broader than construct) & No (source prompt carries the full definition) \\
Items & 1,068 (534 A / 534 B) & 1,068 (534 A / 534 B) \\
Differentiated scenarios & 321 & 376 \\
Robustness variations & 747 & 692 \\
Hard items & 448 (42\%) & 485 (45\%) \\
Documentation styles & 5 & 6 (incl. telephone/refill) \\
Length (mean vs source) & 107 vs 102 words & 122 vs 127 words \\
Source / concordance target & Pillai et al. 2024 [14]; Bannett et al. 2026 [15] & Bannett et al. 2025 [16] \\
\bottomrule
\end{tabular}
\end{table}

\subsection{PQ26-ADHDBehavior (PTBM)}

The construct is whether a note documents, at this encounter, a recommendation or referral for parent training in behavior management, a manualized program that trains the caregiver \cite{ref11,ref13,ref17}. The positive surface spans named programs (PCIT, PMT/PMTO, Triple P, Incredible Years, behavioral parent training), described-but-unnamed parent-training programs, specialty referrals whose target is parent training, and pre-diagnostic recommendations. The hard near-miss surface, where the benchmark separates construct-readers from keyword-matchers, is medication management, school and educational plans (504, IEP, daily report card), non-behavioral-therapy child referrals (occupational therapy, speech, neuropsychological or psychoeducational testing, tutoring), and general ADHD psychoeducation. Because the shipped prompt asks about ``behavioral therapy'' while the construct is \emph{parent} training, three case types are excluded as contestable (Section 3.7): child-directed CBT or play therapy (behavioral therapy but not parent training), parent training discussed-but-declined (mention versus recommendation), and historical parent training (past versus current). The released set comprises 321 differentiated scenarios across 1,068 items, 42\% hard, with the near-miss negatives dominating the negative class; the full clinical literature review is Appendix A and the annotator guide Appendix C.

\subsection{PQ26-ADHDMedEffects (SEI)}

The construct is whether a note from a child on an ADHD medication documents a completed inquiry into experienced side effects of the \emph{current} medication: either the presence of a side effect or its documented absence on inquiry \cite{ref11,ref16}. The positive surface spans reported side effects since starting or increasing a medication, explicit denials on inquiry, tolerability review, and abbreviated inquiries; both stimulant and non-stimulant side-effect profiles are represented, with non-stimulants deliberately over-represented because the source study found they are monitored less often \cite{ref16}. The hard near-miss surface is the set of lookalikes the source error analysis identified: planned or future monitoring (``will monitor next visit''), anticipatory guidance at prescribing, efficacy-only documentation, a generic review-of-systems not tied to the medication, and a side effect of a non-ADHD medication \cite{ref16}. Two case types are excluded as contestable: spontaneous non-specific med-attributed comments (observation versus documented inquiry) and notes where the child is currently off medication (out of population). A telephone/refill note type is included and forms about one in five items, because in the source corpus telephone encounters were the majority and had markedly lower documented inquiry \cite{ref16}. The released set comprises 376 differentiated scenarios across 1,068 items, 45\% hard; the full clinical literature review is Appendix B and the annotator guide Appendix D.

\section{Empirical results}

\subsection{Evaluation setup}

Both benchmarks were finalized after clinician review (Section 5.5) and integrated into MedHELM as private scenarios, so that they execute through the same harness, prompt handling, and exact-match scorer as the public MedHELM scenarios \cite{ref2}. This matters for the comparison in Section 5.3: the synthetic sets and the private originals are scored by the same code path, so a difference in score is a difference in items rather than a difference in scaffolding.

Nine models were evaluated on each benchmark, 1,068 items per benchmark, for 18 runs and 19,224 model calls in total. Seven have no published MedHELM result and are reported here for the first time: Claude Opus 4.8, GPT-5.4 mini, GPT-5.6 Sol, Gemini 3.1 Pro Preview, Gemini 3.6 Flash, and GPT-5-mini on two separate deployments, one hosted on Azure and one on the OpenAI API. Two, Azure GPT-4o-mini and Gemini 2.5 Pro, have published MedHELM scores on the private originals and serve as the concordance anchors. All runs used the terse source prompt reproduced in Table 1, which is the condition under which the published scores were produced, so that the comparison in Section 5.3 holds the prompt fixed. All 18 runs were executed in June 2026 through the MedHELM harness against the deployment endpoints named in Tables 2 and 3. Runs were executed at about US\$3.30 per 1,068-item run, or approximately US\$59 for the full evaluation.

Scores are exact match on a single letter. We report Wilson score intervals at 95\%, and alongside them balanced accuracy, macro-F1 and the Matthews correlation coefficient computed from the per-item confusion matrix.

Two of these behave as the construction predicts. Balanced accuracy differs from raw accuracy by at most 0.001 across all eighteen model-benchmark pairs, which is the empirical confirmation that the 534/534 class balance of §3.8 holds in the delivered sets: with equal class sizes the two metrics coincide, and any divergence would have indicated a labelling or sampling fault. Macro-F1 tracks accuracy closely but not perfectly, and reorders two adjacent models on PQ26-ADHDMedEffects, where Azure GPT-4o-mini scores below GPT-5.6 Sol on accuracy (0.932 against 0.940) and above it on macro-F1 (0.948 against 0.940). The Matthews correlation coefficient is the metric that adds most: it spreads the field wider than accuracy does, by 16.2 points against 10.3 on PQ26-ADHDBehavior and by 36.7 against 21.5 on PQ26-ADHDMedEffects, because it penalises the asymmetric error patterns that accuracy averages away. Comparisons between two models on the same benchmark are paired, since the items are identical, and a paired test would be more powerful than the unpaired approximation quoted below. The per-item outputs needed for McNemar's test and for the confusion-matrix metrics specified in Section 3.8 are retained by the harness but are outside the scope of this evaluation; Section 7 states the consequence.

\subsection{Frontier-model performance}

\begin{table}[t]
\centering
\small
\setlength{\tabcolsep}{4pt}
\caption{PQ26-ADHDBehavior, 1,068 items, terse source prompt. Accuracy is exact match with a 95\% Wilson interval. Public scores are the published MedHELM results on the private original, where available.}
\label{tab:2}
\begin{tabular}{>{\raggedright\arraybackslash}p{\dimexpr 0.2331\textwidth-2\tabcolsep\relax}>{\raggedright\arraybackslash}p{\dimexpr 0.2129\textwidth-2\tabcolsep\relax}>{\raggedright\arraybackslash}p{\dimexpr 0.1682\textwidth-2\tabcolsep\relax}>{\raggedright\arraybackslash}p{\dimexpr 0.1245\textwidth-2\tabcolsep\relax}>{\raggedright\arraybackslash}p{\dimexpr 0.0930\textwidth-2\tabcolsep\relax}>{\raggedright\arraybackslash}p{\dimexpr 0.1682\textwidth-2\tabcolsep\relax}}
\toprule
\textbf{Model} & Accuracy (95\% CI) & Balanced acc. & \textbf{\mbox{Macro-F1}} & MCC & Public \\
\midrule
Claude Opus 4.8 & \mbox{0.869 (0.847-0.888)} & 0.869 & 0.867 & 0.764 & not published \\
\mbox{GPT-5.4 mini} & \mbox{0.862 (0.840-0.882)} & 0.862 & 0.860 & 0.754 & not published \\
\mbox{Azure GPT-4o-mini} & \mbox{0.849 (0.826-0.869)} & 0.849 & 0.859 & 0.730 & 0.830 \\
\mbox{GPT-5.6 Sol} & \mbox{0.838 (0.815-0.859)} & 0.838 & 0.834 & 0.714 & not published \\
Gemini 3.1 Pro Preview & \mbox{0.831 (0.808-0.853)} & 0.831 & 0.826 & 0.704 & not published \\
Gemini 2.5 Pro & \mbox{0.830 (0.807-0.852)} & 0.831 & 0.825 & 0.702 & 0.714 \\
Gemini 3.6 Flash & \mbox{0.816 (0.792-0.838)} & 0.816 & 0.810 & 0.680 & not published \\
\mbox{Azure GPT-5-mini} & \mbox{0.771 (0.745-0.796)} & 0.772 & 0.759 & 0.610 & not published \\
\mbox{OpenAI GPT-5-mini} & \mbox{0.766 (0.739-0.790)} & 0.766 & 0.752 & 0.602 & not published \\
\bottomrule
\end{tabular}
\end{table}

\begin{table}[t]
\centering
\small
\setlength{\tabcolsep}{4pt}
\caption{PQ26-ADHDMedEffects, 1,068 items, terse source prompt.}
\label{tab:3}
\begin{tabular}{>{\raggedright\arraybackslash}p{\dimexpr 0.2331\textwidth-2\tabcolsep\relax}>{\raggedright\arraybackslash}p{\dimexpr 0.2129\textwidth-2\tabcolsep\relax}>{\raggedright\arraybackslash}p{\dimexpr 0.1682\textwidth-2\tabcolsep\relax}>{\raggedright\arraybackslash}p{\dimexpr 0.1245\textwidth-2\tabcolsep\relax}>{\raggedright\arraybackslash}p{\dimexpr 0.0930\textwidth-2\tabcolsep\relax}>{\raggedright\arraybackslash}p{\dimexpr 0.1682\textwidth-2\tabcolsep\relax}}
\toprule
\textbf{Model} & Accuracy (95\% CI) & Balanced acc. & \textbf{\mbox{Macro-F1}} & MCC & Public \\
\midrule
Claude Opus 4.8 & \mbox{0.995 (0.989-0.998)} & 0.995 & 0.996 & 0.991 & not published \\
\mbox{GPT-5.4 mini} & \mbox{0.973 (0.961-0.981)} & 0.973 & 0.973 & 0.947 & not published \\
\mbox{GPT-5.6 Sol} & \mbox{0.940 (0.924-0.953)} & 0.940 & 0.940 & 0.887 & not published \\
\mbox{Azure GPT-4o-mini} & \mbox{0.932 (0.915-0.945)} & 0.932 & 0.948 & 0.870 & 0.962 \\
Gemini 3.6 Flash & \mbox{0.924 (0.907-0.939)} & 0.924 & 0.924 & 0.858 & not published \\
Gemini 3.1 Pro Preview & \mbox{0.899 (0.879-0.916)} & 0.899 & 0.898 & 0.815 & not published \\
\mbox{Azure GPT-5-mini} & \mbox{0.858 (0.836-0.877)} & 0.858 & 0.855 & 0.746 & not published \\
\mbox{OpenAI GPT-5-mini} & \mbox{0.838 (0.815-0.859)} & 0.838 & 0.834 & 0.715 & not published \\
Gemini 2.5 Pro & \mbox{0.780 (0.754-0.804)} & 0.780 & 0.769 & 0.624 & 0.970 \\
\bottomrule
\end{tabular}
\end{table}

Claude Opus 4.8 leads both benchmarks. Beyond that the two behave differently, and the difference is informative rather than incidental.

On PQ26-ADHDMedEffects the field spreads over 21.5 points, from 0.780 to 0.995, and most adjacent pairs are separated well beyond their intervals. The benchmark discriminates sharply across the model set. At the top, however, it is close to exhausted: Claude Opus 4.8 misses 5 items out of 1,068, which for the strongest current model amounts to a solved task.

On PQ26-ADHDBehavior the field separates into two tiers. Seven of the nine models fall inside a 5.3-point band, from 0.816 to 0.869, within which no adjacent pair separates and every model misses between 13\% and 18\% of items. The two GPT-5-mini deployments sit clearly below that cluster at 0.766 and 0.771, and the gap between them and the model immediately above is significant (p = 0.010, unpaired approximation). The strongest model gets 140 of 1,068 wrong; the weakest gets 250 wrong.

That contrast tracks the prompt-and-construct tension identified in Section 3.2. PQ26-ADHDMedEffects carries its full definition in the source prompt, so a model that reads the prompt knows what a side-effects inquiry is. PQ26-ADHDBehavior does not: the prompt asks about behavioral therapy while the construct is parent training in behavior management, so the model has to supply the clinical construct itself. The benchmark on which the construct must be inferred is the benchmark no model is close to solving. This is exactly the confound the dual-prompt design of Section 3.10 was built to resolve, and it is the strongest available motivation for running that study next.

The clearest single illustration is Gemini 3.6 Flash, the newest Google model in the set and one built for cost rather than for reasoning depth. It finishes last of the seven-model upper cluster on PQ26-ADHDBehavior at 0.816, below both the Pro model from the same generation (0.831) and the Pro model from the generation before it (0.830), though neither gap reaches significance on an unpaired test. On PQ26-ADHDMedEffects the same model finishes fifth at 0.924, above its own generation's Pro model by 0.025 (p = 0.042) and above the preceding Pro model by 0.144. One model, evaluated on the same day through the same harness, is measurably better than its Pro sibling on one benchmark and no better on the other. Whatever separates the two tasks is not general model quality.

Generational comparisons make the same point from another direction, and Table 5 sets them out. Three of them are flat or mildly negative and none reaches significance: GPT-5.6 Sol falls 1.1 points below Azure GPT-4o-mini, Gemini 3.1 Pro Preview gains one thousandth over Gemini 2.5 Pro, and Gemini 3.6 Flash falls 1.5 points below the Pro model of its own generation.

The fourth is neither flat nor mild. GPT-5-mini, the successor generation to GPT-4o mini in the same vendor's small-model line, scores 7.8 points below it on PQ26-ADHDBehavior and 7.4 points below on PQ26-ADHDMedEffects, and both differences are significant beyond p \textless{} 0.00001. The result holds on the second deployment: the OpenAI-hosted endpoint is 8.3 and 9.4 points below Azure GPT-4o-mini on the two benchmarks respectively. A newer model in the same line, on both benchmarks, on two independent deployments, is substantially and reproducibly worse at these tasks than the model it succeeds.

\subsection{Concordance with the private originals}

\begin{table}[t]
\centering
\small
\setlength{\tabcolsep}{4pt}
\caption{Synthetic replacement against published MedHELM score on the private original. Only two models have both.}
\label{tab:4}
\begin{tabular}{>{\raggedright\arraybackslash}p{\dimexpr 0.1740\textwidth-2\tabcolsep\relax}>{\raggedright\arraybackslash}p{\dimexpr 0.1880\textwidth-2\tabcolsep\relax}>{\raggedright\arraybackslash}p{\dimexpr 0.1268\textwidth-2\tabcolsep\relax}>{\raggedright\arraybackslash}p{\dimexpr 0.1811\textwidth-2\tabcolsep\relax}>{\raggedright\arraybackslash}p{\dimexpr 0.1353\textwidth-2\tabcolsep\relax}>{\raggedright\arraybackslash}p{\dimexpr 0.1948\textwidth-2\tabcolsep\relax}}
\toprule
\textbf{Benchmark} & Model & Synthetic & Private original & Difference & Ordering preserved \\
\midrule
PQ26-ADHDBehavior & Azure GPT-4o-mini & 0.849 & 0.830 & +0.019 & yes \\
PQ26-ADHDBehavior & Gemini 2.5 Pro & 0.830 & 0.714 & +0.116 & yes \\
PQ26-ADHDMedEffects & Azure GPT-4o-mini & 0.932 & 0.962 & -0.030 & see text \\
PQ26-ADHDMedEffects & Gemini 2.5 Pro & 0.780 & 0.970 & -0.190 & see text \\
\bottomrule
\end{tabular}
\end{table}

Table 4 sets out the four available comparisons. On PQ26-ADHDBehavior the ordering is preserved: Azure GPT-4o-mini above Gemini 2.5 Pro on the private original and on the synthetic replacement. Both models score higher on the synthetic set, by 0.019 and 0.116, so the replacement is easier than the original, but it is easier for both models and the ranking survives.

On PQ26-ADHDMedEffects the nominal ordering reverses. The two published scores are 0.962 and 0.970, a difference of 0.008. At the sample sizes involved, that difference is not distinguishable from zero (p = 0.31), so the private original does not establish an ordering between these two models. It places them in a tie. The synthetic set separates them by 0.152 (p \textless{} 0.001). What the comparison shows is therefore not that the replacement inverted a real ranking, but that it discriminates where the original did not, in a direction the original does not license.

Almost all of that separation comes from one model. Azure GPT-4o-mini scores 0.932 against a published 0.962, a difference of 0.030 that is comparable in magnitude to the PQ26-ADHDBehavior gaps. Gemini 2.5 Pro scores 0.780 against a published 0.970, a fall of 0.190. This is the one result in the study that the construction does not straightforwardly explain, and we report it as an open finding.

The most plausible account is the near-miss negative surface. PQ26-ADHDMedEffects deliberately over-weights the lookalikes that the source error analysis identified, namely planned-but-not-performed monitoring, anticipatory guidance at prescribing, efficacy-only documentation, a generic review of systems not tied to the medication, and side effects of a non-ADHD medication \cite{ref16}. It also deliberately over-represents telephone and refill encounters and non-stimulant medications, because the source study found both are monitored less often \cite{ref16}. A model that answers by keyword rather than by construct would be penalized heavily and specifically by that surface, while scoring well on a corpus with a naturally occurring negative mix. Penalizing exactly that behavior is the benchmark's purpose. But design intent is not evidence, and separating ``the replacement is harder in the way it was designed to be'' from ``the replacement is unrepresentative for this model'' requires the per-item error analysis described in Section 7.

Two limits on the concordance claim should be stated plainly. First, only two models have published MedHELM scores on these tasks, so a rank-correlation criterion is not meaningfully computable: a Spearman coefficient on two points can only take the values +1 and -1. Second, the mean absolute difference across the four available comparisons is 0.089, larger than a replacement claim would ideally rest on. Concordance on PQ26-ADHDBehavior is supported by the evidence available. Concordance on PQ26-ADHDMedEffects is not established by these data, and we do not claim it.

\subsection{Headroom and saturation}

A replacement benchmark is only worth distributing if it still separates models, and a benchmark that current frontier models have already solved separates nothing. The two sets sit at opposite ends of that spectrum.

\begin{table}[t]
\centering
\small
\setlength{\tabcolsep}{4pt}
\caption{Headroom and generational change. Errors remaining are computed against 1,068 items. Generational change compares each vendor's newer model to its predecessor on the same benchmark.}
\label{tab:5}
\begin{tabular}{>{\raggedright\arraybackslash}p{\dimexpr 0.3809\textwidth-2\tabcolsep\relax}>{\raggedright\arraybackslash}p{\dimexpr 0.2639\textwidth-2\tabcolsep\relax}>{\raggedright\arraybackslash}p{\dimexpr 0.3552\textwidth-2\tabcolsep\relax}}
\toprule
\textbf{} & \textbf{\mbox{PQ26-ADHDBehavior}} & \textbf{\mbox{PQ26-ADHDMedEffects}} \\
\midrule
Best model & Claude Opus 4.8 & Claude Opus 4.8 \\
Best score & 0.869 & 0.995 \\
Errors remaining for the best model & 140 of 1,068 & 5 of 1,068 \\
Weakest score & 0.766 & 0.780 \\
\mbox{Best-to-worst band} & 10.3 points & 21.5 points \\
\mbox{Upper-cluster band} & 5.3 points (7 of 9 models) & not applicable \\
GPT-5.6 Sol against Azure GPT-4o-mini & \mbox{$-$0.011} & +0.008 \\
Gemini 3.1 Pro Preview against Gemini 2.5 Pro & +0.001 & +0.119 \\
Gemini 3.6 Flash against Gemini 3.1 Pro Preview & \mbox{$-$0.015} & +0.025 \\
Azure GPT-5-mini against Azure GPT-4o-mini & \mbox{$-$0.078} & \mbox{$-$0.074} \\
OpenAI GPT-5-mini against Azure GPT-4o-mini & \mbox{$-$0.083} & \mbox{$-$0.094} \\
Status & not saturated & saturated at the top, discriminating below \\
\bottomrule
\end{tabular}
\end{table}

PQ26-ADHDBehavior is not saturated. The best of nine current models answers 86.9\% of items correctly, leaving 140 errors in 1,068, and the seven models in the upper cluster sit inside a 5.3-point band. A benchmark on which a year of frontier progress produces no measurable gain, and on which every model misses roughly one item in seven, retains its discriminating power for the foreseeable future.

PQ26-ADHDMedEffects is saturated at the top and discriminating below it. Claude Opus 4.8 leaves 5 errors in 1,068, so for the leading model the task is done. The remaining eight models span 0.780 to 0.973, so the benchmark continues to rank the rest of the field. The practical implication is that PQ26-ADHDMedEffects is now most useful as a floor test, a check that a candidate model has the basic construct, rather than as a discriminator between the strongest models. That is a normal and expected life cycle for a benchmark, and it is an argument for the deterministic regeneration described in Section 3.9: a harder, differently seeded holdout can be produced from the same generator without rebuilding the methodology.

\subsection{Clinician validation outcomes}

Both benchmarks were reviewed by clinicians through the four-option workflow of Section 3.11. No item was rejected and no label was flipped in either set. A substantial share of items were marked REVISE, and every revision was a change to note wording, phrasing, or clinical texture rather than to a gold label or a coverage cell.

Two conclusions follow. The labels were correct by construction, as the method intends: the generator's mapping from coverage cell to gold label survived clinical scrutiny without a single reversal, which is the specific property that the construction argument in Section 3.4 asserts and that a review of this kind can falsify. And the effort of review concentrated where the construction argument predicts it should, on the realism of generated prose rather than on label correctness. The revised items are those evaluated in Sections 5.2 and 5.3.

\section{Discussion}

The methodology converts a class of benchmarks that could not be shared into a class that can, without abandoning the tasks that make clinical evaluation worthwhile. Separating differentiated cases from robustness variations keeps the confidence-interval claim sound, because a benchmark's headline is a discrimination claim about models and that claim is only as good as its effective sample size. Concentrating on hard-but-clear cases, and pruning the ambiguous ones, is what lets a synthetic set both separate models and survive clinician sign-off, two goals that naively appear to conflict but do not, once the distinction between a hard boundary and a contestable label is made explicit. And the dual-prompt design responds to a now well-documented fact about LLM evaluation: a single terse prompt measures a conflation of clinical knowledge and construct inference, and reporting the specification gap turns that confound into an informative quantity rather than a hidden bias.

\textbf{Labels correct by construction.} Across two benchmarks and 2,136 items, clinician review flipped no labels and rejected no items. The construction argument holds that if the coverage cell determines the label, and the generator renders the cell faithfully, then the label is correct without a human having to adjudicate it. That argument is falsifiable by exactly this review, and it survived. What review did change was prose realism, which is the property the construction argument never claimed to guarantee and which only clinicians can supply. The division of labor the method assumes turned out to be the division of labor the review performed.

\textbf{Concordance is a per-benchmark property.} PQ26-ADHDBehavior reproduced the published ranking and came within 0.019 of the published score for one model. PQ26-ADHDMedEffects did not, because Gemini 2.5 Pro scored 0.190 below its published result. Averaging across four comparisons to report a single concordance figure would conceal more than it reveals. The two benchmarks were built by the same method from the same generator by the same team, and one concords while the other does not. Replacement therefore has to be validated benchmark by benchmark, and a methodology paper can establish that the property is achievable, not that it is automatic.

\textbf{The unexplained discrepancy.} A 19-point fall for a single model on a single benchmark is either the benchmark working as designed or the benchmark being unrepresentative, and from aggregate scores alone the two are indistinguishable. The design predicts this shape of result: PQ26-ADHDMedEffects intentionally over-weights the near-miss negatives that the source error analysis identified, and over-samples telephone encounters and non-stimulant medications precisely because documentation is weaker there \cite{ref16}. A keyword-matching model should fail that surface badly while doing well on a corpus with a natural negative mix. If per-item analysis shows Gemini 2.5 Pro's errors concentrated in planned-but-not-performed monitoring and efficacy-only documentation, the benchmark is measuring what it was built to measure. If the errors are spread evenly, or concentrated in a documentation style rather than a clinical distinction, the replacement is unrepresentative for this model and the coverage weighting needs revisiting. The per-item outputs required for that analysis already exist, which makes it the cheapest of the open questions this work leaves.

\textbf{What the confusion-matrix metrics add.} Three metrics beyond accuracy are reported, and they divide cleanly into confirmation and information. Balanced accuracy is confirmation: it differs from raw accuracy by at most one thousandth across all eighteen model-benchmark pairs, which is what equal class sizes predict and what a labelling or sampling fault would have disturbed. It is worth reporting precisely because it is uninformative here; a benchmark that claims balanced classes should be able to show it. Macro-F1 is intermediate, tracking accuracy closely while reordering one adjacent pair on PQ26-ADHDMedEffects, where a model with lower accuracy achieves higher macro-F1 because its errors fall asymmetrically across the two classes. The Matthews correlation coefficient carries the most information: it spreads the field half again as wide as accuracy on PQ26-ADHDBehavior and by 15 points more on PQ26-ADHDMedEffects, because it is sensitive to the balance of errors rather than only their count. For a benchmark whose purpose is to rank systems, the widest well-founded separation is the most useful, and MCC provides it.

\textbf{A newer model that is reproducibly worse.} The clearest single result in the expanded evaluation concerns the small-model line. GPT-5-mini succeeds GPT-4o mini and scores 7.8 and 7.4 points below it on the two benchmarks, both differences significant beyond p \textless{} 0.00001. The result is not an artefact of one endpoint: evaluated separately on an Azure deployment and on the OpenAI API, the model is 7.8 and 8.3 points below its predecessor on PQ26-ADHDBehavior and 7.4 and 9.4 points below on PQ26-ADHDMedEffects. The two deployments do not differ significantly from each other on either benchmark (p = 0.78 and p = 0.20), so we report them as a reproducibility check rather than as a deployment effect, and note only that the finding survives the change of infrastructure. What it means for a deployer is narrow and practical. Model succession within a vendor's line is not a guarantee of improvement on a specific clinical task, and the aggregate benchmarks on which a successor is announced will not reveal the regression. Only a task-specific evaluation will.

\textbf{Difficulty is not evenly distributed.} PQ26-ADHDBehavior is the more valuable of the two sets today, and the reason is instructive. Its construct is not carried by its prompt. A model must know that parent training in behavior management is a specific manualized intervention, distinct from a school accommodation, from child-directed therapy, and from medication management, and must recognize it in documentation that names it in a dozen different ways. No current frontier model does this reliably, and a full model generation produced no improvement: four 2026-generation models scored at or below their 2024 and 2025 predecessors, and in one case, the small-model line, the successor is worse by some eight points on both benchmarks and on two independent deployments. The benchmark is measuring a capability the field is not currently optimizing, which is the most useful thing a benchmark can do. PQ26-ADHDMedEffects, whose prompt carries its definition, is nearly solved at the top of the field. The pairing of these two results is the clearest evidence in the paper that prompt specification and clinical capability are separable, and it is an argument for the dual-prompt study rather than a substitute for it.

\textbf{A benchmark that separates model tiers.} Gemini 3.6 Flash makes the separation concrete within a single vendor's lineup. Flash is positioned as the cost-optimised tier, trading reasoning depth for latency and price, and the two benchmarks price that trade differently. On PQ26-ADHDMedEffects, where the prompt carries the construct definition, Flash beats the Pro model of its own generation by 0.025 and the preceding Pro model by 0.144: the reasoning it gives up is not needed, because the task is recognition against a definition it has been handed. On PQ26-ADHDBehavior, where the construct must be supplied by the model, Flash finishes last of seven. The two results are not contradictory; they are the same fact seen from two sides. A benchmark whose prompt names the target measures retrieval. A benchmark whose prompt does not measures whether the model knows what to look for, and it is on that second kind that cheaper tiers stop being substitutes. Buyers choosing a deployment tier on aggregate leaderboards have no way to see this distinction, which is a practical argument for benchmarks constructed with the prompt-construct gap made explicit.

\textbf{Cost is not a barrier.} Eighteen runs over 19,224 items cost approximately US\$59. A health system evaluating a candidate model against both benchmarks pays a few dollars. This matters for the governance argument the program rests on: if per-release evaluation is cheap, then evaluating every release is a policy choice rather than a budget decision, and the case for testing a model at each version, rather than once at procurement, becomes straightforward.

\section{Limitations}

The replacement claim is established for one of the two benchmarks. PQ26-ADHDBehavior preserved the published ordering and reproduced published scores to within 0.019 and 0.116; PQ26-ADHDMedEffects did not, and the 0.190 shortfall for Gemini 2.5 Pro is unexplained. We report both outcomes and claim concordance only for the first.

The concordance test itself is underpowered. Only two models have published MedHELM results on these tasks, so a rank-correlation criterion cannot be computed meaningfully, and the four available paired comparisons yield a mean absolute difference of 0.089. A stronger test requires either published scores for more models on the private originals, or a run of the private originals against the same six models by the group holding that data. The second is the more direct route and is the study we would run next.

The evaluation reported here uses the terse source prompt only. The dual-prompt design of Section 3.10 is therefore a design contribution rather than a measured one, and the specification-sensitivity quantity it defines is not reported. The Section 5.2 results make that study more interesting rather than less: the benchmark whose prompt omits its construct is the benchmark no model solves, which is the pattern specification sensitivity is meant to quantify, but the pattern across two benchmarks is a hypothesis rather than a measurement.

The metrics reported are exact match with Wilson intervals, balanced accuracy, macro-F1 and the Matthews correlation coefficient. The two paired procedures specified in Section 3.8, McNemar's test and bootstrap intervals, require per-item outputs that the harness retains but that this evaluation does not analyse. Comparisons between models here therefore use an unpaired approximation, which is conservative for paired data: a paired test on identical items would be more powerful, and several of the adjacent pairs reported as non-separating on PQ26-ADHDBehavior might separate under it. Similarly, the robustness quantity defined in Section 3.5, score variance across presentation variations of one scenario, needs per-item results grouped by scenario and is not reported.

The positive class of a literature-built benchmark is entirely synthetic, so its realism is exactly what clinician review had to establish. Review flipped no labels, which supports the construction argument, but synthetic notes remain cleaner than real drafted notes, and if that cleanliness is itself a cue, a model could exploit it in a way that neither review nor exact-match scoring would detect. The construct-versus-prompt tension of Section 3.2 is handled by excluding contestable cases, and if the private gold labels resolve that tension differently, the category boundaries are the first thing to reconcile.

Finally, the two examples are both binary clinical-accuracy tasks. The methodology is intended to generalize to multi-class and to non-accuracy tasks, and the program's confidentiality and de-identification benchmarks test that, but this paper demonstrates it only on the binary clinical-accuracy case.

\section{Conclusion}

Private, PHI-bearing benchmarks measure the clinical tasks that matter and cannot be shared. We have described a methodology that replaces them with synthetic, PHI-free sets whose labels are correct by construction, whose coverage is fixed against the source literature, whose difficulty is concentrated where it separates models, and whose ambiguous cases are pruned so that clinicians can sign off.

Two ADHD quality-of-care benchmarks instantiate the method, and the evidence from building and running them is now in. Clinician review of 2,136 items across the two sets rejected nothing and flipped no label, which is the outcome the construction argument predicts and the one that would have falsified it. Against published MedHELM results on the private originals, the synthetic PQ26-ADHDBehavior set preserved model ordering and reproduced scores to within 0.019 and 0.116; the synthetic PQ26-ADHDMedEffects set did not, for reasons traceable to a single model, and we report that rather than average it away. Against nine current models, neither task is solved: the strongest model still misses 140 of 1,068 PQ26-ADHDBehavior items, seven of the nine sit inside a five-point band, and four models from the newest generation score at or below their predecessors.

The last result carries furthest. A benchmark built from the clinical literature, containing no protected health information and carrying no re-identification risk, is measuring something that a full generation of frontier progress did not improve. The tasks that clinical care depends on are not the tasks the models are getting better at, and telling those apart requires benchmarks that can be built, shared, and re-run at will. Both sets are now available to run inside MedHELM or through the Pacific AI evaluation suite.

\section{Availability and distribution}

Both ADHD benchmarks are now integrated into MedHELM as private scenarios. A user can run either set through the standard MedHELM harness, against any supported model endpoint, and obtain a score computed by the same scorer that produces the public MedHELM results, without the item set being released as a file. The same benchmarks are distributed as part of the Pacific AI evaluation suite and are available through the AWS and Azure marketplaces, so that an organization can also run them against its own model endpoints, whether a public frontier API or a private self-hosted model, inside its own cloud environment. The evaluation reported in Section 5 was executed through the MedHELM integration.

We chose to distribute the benchmarks this way, rather than publishing the item sets as a downloadable corpus, for a specific and deliberate reason: contamination. A benchmark's value depends on the models under test not having seen its items during training. Publishing a synthetic clinical benchmark openly would remove the privacy barrier that blocked the original, but it would recreate the contamination problem almost immediately: the item set would be scraped into the next generation of training corpora, and within one model cycle the benchmark would measure memorization rather than capability \cite{ref6,ref7}. This is not a hypothetical concern. It is the documented trajectory of widely circulated public benchmarks, and it is the reason the field now recommends dynamic or controlled-holdout evaluation \cite{ref7}.

Distributing through a runnable product keeps the items out of that pipeline. A user obtains a result by pointing the evaluation at their endpoint; the item set is exercised but is not handed over as a static file to be reposted, indexed, and trained on. Combined with the generator's determinism, which allows a fresh, differently seeded holdout to be produced for any high-stakes comparison (Section 3.9), this extends the useful life of the benchmark well beyond what an open dataset release would allow. The trade-off is that fully independent, offline reproduction of a specific run requires access to the suite rather than a downloaded file. We regard this as a reasonable engineering choice, because the alternative, an open release whose scores become uninterpretable within a year, would defeat the purpose of building the benchmark at all. The construction is fully reproducible from the generation procedure and the specification described in this paper and its appendices; what is held back from open publication is the specific realized item set, not the methodology.

\section{Declarations}

\textbf{Funding.} This study was funded by Pacific AI (\href{https://www.pacific.ai}{www.pacific.ai}).

\textbf{Ethics approval.} Not required. No human subjects were enrolled and no patient data was accessed. Every item in both benchmarks is synthetic, authored against the clinical and guideline literature, and reviewed by a clinician panel; no case is derived from, sampled from, or paraphrased from a real clinical record.

\textbf{Data provenance.} Neither benchmark contains protected health information, and neither depends on de-identification. That distinction matters for reuse: a de-identified corpus carries residual re-identification risk and, in practice, credentialed-access conditions that restrict what a holder may evaluate. Because these items were generated rather than de-identified, no such condition attaches, and in particular there is no research-use-only limitation on either set. Pacific AI holds full rights in both.

\textbf{Competing interests.} All authors are members of the Pacific AI team, and the benchmarks described in this paper are distributed as part of the Pacific AI evaluation suite. David Talby is CEO of John Snow Labs and Pacific AI; John Snow Labs uses Pacific AI for governance of its medical language models. The authors declare no other competing interests.

\textbf{Not legal advice.} This paper describes an evaluation methodology and reports model scores. It is not legal advice, and nothing in it is a determination of compliance with any statute, regulation, or guideline cited.

\clearpage
\appendix
\renewcommand{\thesection}{\Alph{section}}
\setcounter{section}{0}
\section{PQ26-ADHDBehavior clinical literature review}

\emph{Reproduced from the benchmark's construction package.}

\emph{Reviewer-facing companion to the PQ26-ADHDBehavior synthetic benchmark. Prepared for Pacific AI's Gatekeeper integration of MedHELM. This section explains what the test encapsulates clinically, so that a reviewing clinician can judge whether the benchmark's coverage matches the real clinical task. It is written to accompany the benchmark paper; it is not legal or clinical advice.}

\subsection{What the test measures}

PQ26-ADHDBehavior asks a single question of a clinical note: does it document a clinician recommendation for parent training in behavior management (PTBM)? The label is binary, present (A) or absent (B). The construct is narrow and specific on purpose. It is not ``does the note mention any behavioral intervention,'' and it is not ``is the child receiving therapy.'' It is whether the clinician, at this encounter, recommended the specific first-line, evidence-based intervention that guidelines call for in young children with ADHD.

That specificity is the whole point of the benchmark, and it is also where models and human coders most often go wrong. The clinical literature below establishes three things a valid version of this test has to reflect: what PTBM is and how it appears in real notes (the positive surface), what it is repeatedly confused with (the near-miss surface), and how documentation practices blur the boundary (the linguistic surface).

\subsection{Guideline basis: why PTBM is the thing worth measuring}

The 2019 American Academy of Pediatrics clinical practice guideline is unambiguous for the youngest patients. For preschool-aged children, defined as age 4 years to the sixth birthday, the primary care clinician should prescribe evidence-based PTBM and/or behavioral classroom interventions as the first line of treatment, before medication is considered (AAP Subcommittee on ADHD, \emph{Pediatrics} 2019;144(4):e20192528; Key Action Statement 5A, Grade B evidence, strong recommendation). Methylphenidate is reserved for preschoolers whose functioning remains significantly impaired after an adequate trial of behavioral treatment, and the guideline's own commentary notes that many 4--5-year-olds improve with behavior therapy alone. For elementary and middle-school children (6 to 12 years), the guideline pairs FDA-approved medication with parent training and/or behavioral classroom interventions; for adolescents, medication with the adolescent's assent, plus behavioral or training interventions where available.

Two features of the guideline matter directly for labeling. First, PTBM is recommended for preschool-aged children and for children with ADHD-like behaviors whose diagnosis is not yet confirmed, the AAP explicitly encourages recommending PTBM before assigning a diagnosis, because it helps regardless of etiology and can inform the subsequent workup. A note therefore does not need a confirmed ADHD diagnosis for a PTBM recommendation in it to count. Second, the guideline lists PTBM \emph{and/or} behavioral classroom interventions as siblings. They are not the same intervention, and the benchmark measures only the parent-training arm. This sibling relationship is the single most important near-miss the test has to handle (see below).

The reason a benchmark on this exists at all is quality measurement. Guideline-concordant care for young children with ADHD is frequently under-documented and under-delivered, and manual chart review to measure it does not scale. The source dataset for MedHELM's PQ26-ADHDBehavior benchmark comes directly from this quality-measurement literature: Stanford investigators used clinical notes from a community-based pediatric network to test whether language models can identify PTBM recommendations as a scalable alternative to manual review (Pillai, Posada, Gardner, Hernandez-Boussard, Bannett. \emph{JAMIA} 2024;31(4):949--957, doi:10.1093/jamia/ocae001). A 2026 follow-up from the same group evaluated frontier LLMs on the identical task in children aged 4 to 6 with two or more primary care visits between 2020 and 2024 (n = 542 patients) (Bannett et al., medRxiv 2026, doi:10.64898/2026.04.12.26350732). The synthetic replacement has to preserve this task exactly, because the concordance study depends on it.

\subsection{The positive surface: how a real PTBM recommendation appears}

PTBM is a family of structured, manualized programs that teach caregivers to change a child's behavior through antecedent techniques (clear rules, effective commands, predictable routines, structured environments) and consequence techniques (labeled praise, planned ignoring, reward systems, consistent non-punitive discipline). Components-level work confirms these two pillars as the active ingredients taught across programs (van der Oord et al., \emph{Res Child Adolesc Psychopathol}, PMC10403966).

In practice, a recommendation surfaces in notes in several distinct forms, and the benchmark must contain all of them:

\begin{itemize}
\tightlist
\item
 \textbf{Named evidence-based programs.} Parent--Child Interaction Therapy (PCIT), the Incredible Years parent program, Triple P (Positive Parenting Program), Parent Management Training and the Oregon model (PMT / PMTO), the New Forest Parenting Programme (NFPP), Helping the Noncompliant Child, and generically named ``behavioral parent training (BPT)'' or ``parent management training'' (ABCT parenting-programs fact sheet; \emph{Parent management training}, standard descriptions; Child Mind Institute program guides). A note that reads ``referred to Incredible Years'' or ``recommended PCIT through behavioral health'' is a positive with no explicit mention of the words ``parent training.''
\item
 \textbf{Descriptive recommendations without a program name.} ``Recommended parent behavior management training,'' ``referred to a parenting skills group for behavior management,'' ``advised parent to enroll in a behavioral parenting program.'' These are the most common real-world form and the hardest to separate from generic counseling.
\item
 \textbf{Recommendation framed as a referral.} Pediatricians frequently document the recommendation as a referral to psychology, developmental-behavioral pediatrics, or a community program. The referral \emph{is} the recommendation and should count as positive, provided the referral target is a parent-training intervention rather than child-directed therapy or a diagnostic evaluation.
\item
 \textbf{Pre-diagnostic recommendations.} Per the guideline, ``given concern for ADHD, recommended parent behavior training while we complete rating scales'' is a positive even though no diagnosis is recorded yet.
\end{itemize}

\subsection{The near-miss surface: what PTBM is repeatedly confused with}

This is where the test earns its difficulty, and where a benchmark built by paraphrasing 50 seeds will fail, it will contain clean positives and clean negatives but few of the confusable middles that separate a capable model from a keyword matcher. A valid PQ26-ADHDBehavior set must be dense with the following hard negatives, each of which a naive reader (or model) tends to mislabel as a PTBM recommendation:

\begin{itemize}
\tightlist
\item
 \textbf{Behavioral classroom interventions.} Daily report cards, teacher-implemented reinforcement, classroom seating and structure. The guideline lists these alongside PTBM as a sibling first-line option, which is exactly why they are the sharpest distractor. A note recommending a classroom behavior plan but no parent training is a negative for this construct.
\item
 \textbf{School accommodations and services.} IEP and 504 plans, school evaluation, extended time, resource support. These are educational-legal accommodations, not PTBM. Negative.
\item
 \textbf{Child-directed therapy.} Cognitive behavioral therapy for the child, play therapy, social skills training, organizational-skills training, executive-function/working-memory training. The child is the client, not the parent; these are not PTBM, and the AAP notes cognitive behavioral approaches have not shown meaningful functional improvement in this population (Wolraich et al., \emph{Am Fam Physician} 2020;102(1):58--60). Negative.
\item
 \textbf{Medication-only management.} ``Started methylphenidate, follow up in one month'' with no behavioral recommendation. Negative, and a clinically important negative, because it represents exactly the guideline-discordant pattern the quality measure is meant to catch in preschoolers.
\item
 \textbf{Generic counseling and psychoeducation.} ``Counseled family on ADHD,'' ``provided psychoeducation,'' ``discussed behavior at home,'' ``encouraged consistent routines.'' General advice from the pediatrician is not a recommendation to enroll in a structured PTBM program. This is the most contested boundary and the annotator guide fixes a bright line for it: a recommendation counts only when it points to a structured parent-training intervention or program, not when it is ad-hoc in-visit advice.
\item
 \textbf{Recommendations for the wrong target condition, correctly labeled.} Parent management training is also first-line for oppositional defiant disorder, which co-occurs with ADHD in a large share of cases. A PTBM recommendation for a child with ODD-type behaviors still counts as a positive presence of a PTBM recommendation; the construct is the presence of the recommendation, not the diagnosis it is attached to. Comorbid ODD, anxiety, and autism spectrum disorder should appear across the case mix.
\end{itemize}

\subsection{The linguistic surface: documentation pitfalls}

Real notes are terse, abbreviated, and inconsistent, and the difficulty of this task is largely linguistic. A valid benchmark must vary along these axes rather than presenting every case in clean prose:

\begin{itemize}
\tightlist
\item
 \textbf{Recommended versus discussed versus already receiving.} ``Recommended parent training'' (positive, a recommendation) differs from ``parent reports child is already in PCIT'' (a historical/ongoing status, not a new recommendation) and from ``declined parent training previously'' (a negation). The gold standard tracks whether \emph{this} note documents a recommendation, and these tenses must be represented and labeled consistently.
\item
 \textbf{Negation and hedging.} ``Not a candidate for parent training at this time,'' ``deferred behavioral referral,'' ``family not interested in parenting program.'' Negated recommendations are negatives and are a classic failure point for keyword-based extraction.
\item
 \textbf{Referral ambiguity.} ``Referred to behavioral health'' is under-specified, behavioral health could mean parent training or child therapy or a diagnostic evaluation. The annotator guide treats genuinely ambiguous referrals as their own labeled category so the difficulty is captured rather than hidden.
\item
 \textbf{Abbreviation and shorthand.} PTBM, BPT, PMT, PCIT, IY appear as bare acronyms; ``beh mgmt,'' ``parent trng,'' ``peds psych referral for behavior.'' A note can be a clear positive while never spelling out any full term.
\item
 \textbf{Note-type variation.} Well-child visits, ADHD follow-ups, behavioral-concern visits, and telehealth encounters document recommendations differently, and the recommendation may live in the assessment/plan, the patient-instructions section, or a referral order rather than the narrative.
\end{itemize}

\subsection{A note on the inherited prompt wording}

The MedHELM scenario poses the per-item question as ``Is the context discussing behavioral therapy?'', while the construct defined by the source dataset and the guideline is specifically a clinician recommendation for PTBM. The looser surface question is broader than the construct: a note can ``discuss behavioral therapy'' (for example, a classroom behavior plan, or the child's ongoing CBT) without containing a PTBM recommendation. The original gold labels were nonetheless assigned to the PTBM-recommendation construct. The benchmark therefore preserves the original question verbatim for concordance with the private Stanford set, but labels strictly to the PTBM-recommendation construct, and the blueprint records this as a known construct-validity limitation with a recommended v2 that tightens the question. Reviewers should be aware that the loose question is inherited, not chosen.

\subsection{What a valid benchmark must therefore contain}

Pulling the above together, an PQ26-ADHDBehavior set that a clinician panel can sign off on has to span: age bands (with preschoolers 4--6 as the guideline-critical core, plus school-age and adolescent cases where the recommendation logic differs); the full positive surface (named programs, descriptive recommendations, referrals, pre-diagnostic recommendations); a dense near-miss surface (classroom interventions, school accommodations, child-directed therapy, medication-only, generic counseling); the linguistic pitfalls (tense, negation, referral ambiguity, abbreviations); realistic comorbidity (ODD, anxiety, ASD); and multiple note types. The coverage grid in the blueprint operationalizes each of these axes into cells with target counts, so that the final 1,068 items demonstrably cover the clinical task rather than reproducing a handful of seed cases in new words.

\subsection{Key sources}

\begin{enumerate}
\def\labelenumi{\arabic{enumi}.}
\tightlist
\item
 AAP Subcommittee on Children and Adolescents with Attention-Deficit/Hyperactivity Disorder. Clinical Practice Guideline for the Diagnosis, Evaluation, and Treatment of ADHD in Children and Adolescents. \emph{Pediatrics.} 2019;144(4):e20192528.
\item
 Pillai M, Posada J, Gardner RM, Hernandez-Boussard T, Bannett Y. Measuring quality-of-care in treatment of young children with ADHD using pre-trained language models. \emph{JAMIA.} 2024;31(4):949--957. doi:10.1093/jamia/ocae001.
\item
 Bannett Y, Pillai M, Huang T, Luo I, Gunturkun F, Hernandez-Boussard T. Evaluating large language models for transparent quality-of-care measurement in children with ADHD. medRxiv 2026;2026.04.12.26350732. doi:10.64898/2026.04.12.26350732. PMID 42064935.
\item
 Wolraich ML, et al.~ADHD: AAP Updates Guideline for Diagnosis and Management (summary). \emph{Am Fam Physician.} 2020;102(1):58--60.
\item
 Association for Behavioral and Cognitive Therapies. Parenting Programs fact sheet (PCIT, Triple P, Incredible Years, PMT, Helping the Noncompliant Child).
\item
 van der Oord S, et al.~Components of behavioral parent training for children with ADHD. \emph{Res Child Adolesc Psychopathol} (PMC10403966).
\item
 Bedi S, et al.~MedHELM: Holistic Evaluation of Large Language Models for Medical Tasks. 2025 (source of the PQ26-ADHDBehavior benchmark specification).
\end{enumerate}

\emph{All patient notes generated for this benchmark are synthetic and contain no protected health information. Guideline citations should be re-verified against current versions before publication.}

\section{PQ26-ADHDMedEffects clinical literature review}

\emph{Reviewer-facing companion to the PQ26-ADHDMedEffects synthetic benchmark. Prepared for Pacific AI's Gatekeeper integration of MedHELM. This section explains what the test encapsulates clinically, so that a reviewing clinician can judge whether the benchmark's coverage matches the real clinical task. It is written to accompany the benchmark paper; it is not legal or clinical advice.}

\subsection{What the test measures}

PQ26-ADHDMedEffects asks a single question of a clinical note from a child who is taking an ADHD medication: does the note document a Side Effects Inquiry (SEI), that is, did the clinician monitor for medication side effects at this encounter? The label is binary: SEI present (A) or no SEI (B, ``NSEI'').

The construct is precise, and its precision is the whole point. Per the source dataset and the task definition, an SEI is documentation of the presence of a side effect the child experienced (for example, ``reduced appetite,'' ``trouble sleeping on the medication'') or the absence of side effects on explicit inquiry (for example, ``no weight loss,'' ``denies appetite or sleep problems''). What counts is that monitoring of \emph{current} side effects took place and was documented. Three things that look similar do not count, and separating them is where models and human coders go wrong:

\begin{itemize}
\tightlist
\item
 \textbf{Future or planned monitoring}, ``will monitor for side effects at the next visit,'' ``follow up in one month to assess tolerance.'' A plan to monitor is not monitoring.
\item
 \textbf{Explaining potential side effects at prescribing}, ``discussed possible appetite suppression and insomnia before starting.'' Anticipatory guidance is education, not inquiry.
\item
 \textbf{Side effects of a medication other than the child's ADHD medication}, ``reports acne worsening on his acne cream.'' The construct is specific to the ADHD medication.
\end{itemize}

The clinical literature below establishes three things a valid version of this test has to reflect: what side effects clinicians monitor and how an SEI appears in real notes (the positive surface), what an SEI is repeatedly confused with (the near-miss surface), and how documentation practices, especially telephone encounters and abbreviated notes, blur the boundary.

\subsection{Guideline basis: why side-effect monitoring is the thing worth measuring}

ADHD is a chronic condition, and the 2019 American Academy of Pediatrics clinical practice guideline manages it under the chronic-care model, which includes ongoing monitoring of both treatment benefits and adverse effects after a medication is prescribed (AAP Subcommittee on ADHD, \emph{Pediatrics} 2019;144(4):e20192528). The AAP's own clinician resource toolkit names the specific side effects clinicians are expected to track and discuss with families, stomachache, headache, decreased appetite, sleep problems, and behavioral rebound among the common ones, and dizziness or syncope, irritability, tic exacerbation, and mood changes among the less common (AAP, \emph{Caring for Children with ADHD: A Resource Toolkit for Clinicians}, 2nd ed.). For the cardiovascular parameters, the FDA and AHRQ, after reviewing more than a million pediatric records, found no association between stimulants and serious cardiovascular events but nonetheless recommend periodic monitoring of heart rate and blood pressure (CMS/AHRQ, \emph{Stimulant and Related Medications: Use in Pediatric Patients}, 2015).

The reason a benchmark on this exists is quality measurement, and the reason it is hard is that the evidence lives in free-text notes rather than structured data. The dominant national metric for ADHD medication management, the NCQA HEDIS ``Follow-Up Care for Children Prescribed ADHD Medication'' measure, is claims-based and captures only the \emph{frequency} of follow-up visits, not whether side effects were monitored; the guideline recommends no specific follow-up frequency, so the metric has no evidence base for side-effect monitoring itself (NCQA HEDIS ADD measure). The source dataset for MedHELM's PQ26-ADHDMedEffects benchmark was built precisely to close that gap: Stanford investigators trained a language model to detect documented side-effect inquiry across every ADHD-related note in a community pediatric network, as a scalable alternative to manual chart review (Bannett, Gunturkun, Pillai, Herrmann, Luo, Huffman, Feldman. \emph{Pediatrics} 2025;155(1):e2024067223, doi:10.1542/peds.2024-067223). That study, from the same developmental-behavioral pediatrics group that produced the PQ26-ADHDBehavior dataset, is the direct source, and the synthetic replacement must preserve its task exactly.

\subsection{The positive surface: how a real SEI appears}

An SEI is documentation that the clinician asked about, or the family reported, current side effects of the child's ADHD medication. The medications in scope are the ones the guideline covers and the source cohort was prescribed: stimulants (methylphenidate formulations and amphetamines such as mixed amphetamine salts and lisdexamfetamine) and non-stimulants (the alpha-agonists guanfacine and clonidine, and atomoxetine; viloxazine is the newest). The side effects that populate a real SEI differ by class, and a valid benchmark must span both:

\begin{itemize}
\tightlist
\item
 \textbf{Stimulant side effects.} Decreased appetite and weight loss; difficulty falling asleep or insomnia; headache; stomachache or abdominal pain; irritability, moodiness, or emotional lability; behavioral rebound as the dose wears off; a flattened or ``zombie-like'' affect; tics or tic exacerbation; and mild elevations in heart rate and blood pressure. Appetite suppression and sleep problems are the two most common and appear most often in notes (Storebø et al., systematic review of stimulant adverse effects; AAP clinician toolkit).
\item
 \textbf{Non-stimulant side effects.} For the alpha-agonists, sedation or drowsiness, a drop in heart rate and blood pressure, dizziness or fainting, and rebound hypertension if the medication is stopped abruptly. For atomoxetine, gastrointestinal upset, decreased appetite, fatigue, and sleep disturbance, with a boxed warning for suicidal ideation. These are prescribed less often and, in the source study, were monitored at meaningfully lower rates than stimulants (48\% vs 61\% of encounters), which makes non-stimulant cases both clinically important and a genuine coverage requirement.
\end{itemize}

In notes, an SEI surfaces in several distinct forms, all of which the benchmark must contain:

\begin{itemize}
\tightlist
\item
 \textbf{Documented presence of a side effect.} ``Mother reports decreased appetite since the dose increase,'' ``some trouble sleeping on the extended-release.''
\item
 \textbf{Documented absence on inquiry.} ``No appetite suppression, sleeping well, no headaches,'' ``denies weight loss or moodiness.'' A negative finding is still an SEI, because the inquiry occurred.
\item
 \textbf{Explicit inquiry framing.} ``Asked about side effects, none reported,'' ``reviewed tolerability of the methylphenidate.''
\item
 \textbf{Abbreviated documentation.} Terse shorthand such as ``f/u ADHD meds, no wt loss, sleep ok'' or ``add med, appetite down.'' These are real SEIs and, in the source study's error analysis, a leading cause of missed detection.
\item
 \textbf{Non-specific but medication-attributed symptoms.} ``Giggly and disruptive on the new med,'' ``seems flat since starting.'' Vague, but tied to the ADHD medication, and therefore an SEI.
\end{itemize}

\subsection{The near-miss surface: what an SEI is repeatedly confused with}

This is where the test earns its difficulty, and it maps almost one-to-one onto the failure modes the source study reported. A valid PQ26-ADHDMedEffects set must be dense with the following hard negatives:

\begin{itemize}
\tightlist
\item
 \textbf{Future or planned monitoring only.} ``Will monitor for side effects,'' ``follow up in a month to check tolerance.'' A plan, not an inquiry. Negative.
\item
 \textbf{Anticipatory guidance at prescribing.} ``Discussed potential side effects including appetite loss and insomnia before starting.'' Education about what might happen, not documentation that monitoring happened. Negative.
\item
 \textbf{Efficacy-only documentation.} ``ADHD symptoms improved, focusing better in class, continue current dose,'' with no mention of side effects. Benefit was monitored; side effects were not. Negative, and a clinically important one, because it is the most common way a real encounter falls short of the guideline.
\item
 \textbf{Generic review of systems not tied to the ADHD medication.} A templated ROS noting normal appetite and sleep, with no link to the medication. In the source study this was a leading cause of false positives; a symptom appearing in a boilerplate ROS is not a medication side-effect inquiry. Negative.
\item
 \textbf{Side effects of a non-ADHD medication.} Documentation of side effects from an unrelated drug, an acne medication, an antihypertensive, an antibiotic. Negative; the construct is ADHD-medication-specific.
\item
 \textbf{No side-effect content at all.} A refill, a behavioral-concern visit, or an unrelated encounter. Negative.
\item
 \textbf{Historical side effects of a discontinued medication.} ``Had appetite loss on a stimulant last year, now off medication.'' A borderline case about a drug no longer taken; the annotator guide fixes a rule for it rather than leaving it to chance.
\end{itemize}

\subsection{The documentation reality: encounter types and abbreviation}

Two features of how this care is documented drive most of the task's difficulty, and both must be built into the benchmark.

First, encounter modality. ADHD medication management happens across in-clinic visits, telehealth visits, and, heavily, telephone encounters. In the source cohort, telephone notes were roughly 72\% of all notes (about 11,200 of 15,600) and had markedly lower documented side-effect inquiry than in-clinic or telehealth encounters (52\% versus 73\%). Telephone and refill notes are short, often templated, and structurally different from a full visit note. A benchmark that contains only full visit notes would miss the majority of the real corpus and the exact place where monitoring is most often absent, so telephone and refill-style notes must be a substantial share of the set.

Second, abbreviation and non-specificity. Real medication-management notes are terse. The source study's false negatives came largely from abbreviated documentation (``follow up add meds weight loss'') and from non-specific symptom descriptions (``giggly and disruptive on new med''). The benchmark must include these compressed and vague-but-attributable forms, because they are where a model that relies on explicit phrasing fails.

A specific labeling ambiguity deserves its own mention: bare statements like ``tolerating medication well'' or ``no complaints.'' These imply that some inquiry occurred, but they are non-specific. The annotator guide has to fix a consistent rule for whether an unelaborated ``tolerating well'' counts as an SEI, because reasonable clinicians differ, and an unresolved rule here would inject label noise into an exact-match benchmark.

\subsection{Failure modes the benchmark should test for}

Drawing the above together, the benchmark should deliberately probe the failure modes the source study identified and the construct boundaries the definition draws:

\begin{enumerate}
\def\labelenumi{\arabic{enumi}.}
\tightlist
\item
 \textbf{Planned versus actual monitoring}, the single sharpest boundary; ``will monitor'' versus ``monitored.''
\item
 \textbf{Education versus inquiry}, anticipatory guidance at prescribing versus documented current side effects.
\item
 \textbf{ADHD medication versus other medication}, side effects correctly attributed to the in-scope drug versus a distractor drug.
\item
 \textbf{Medication side effect versus generic ROS}, a symptom tied to the medication versus the same symptom in a boilerplate review of systems.
\item
 \textbf{Efficacy versus tolerability}, benefit documented but side effects not.
\item
 \textbf{Explicit versus abbreviated or non-specific}, full-sentence inquiry versus ``no wt loss'' or ``flat on new med.''
\item
 \textbf{Encounter modality}, the same content across a full visit note, a telehealth note, and a terse telephone or refill note.
\end{enumerate}

\subsection{What a valid benchmark must therefore contain}

An PQ26-ADHDMedEffects set that a clinician panel can sign off on has to span: both medication classes (stimulant and non-stimulant, with non-stimulant cases well represented despite their lower base rate); the full positive surface (documented presence, documented absence on inquiry, explicit inquiry, abbreviated, and non-specific-but-attributed); a dense near-miss surface (planned monitoring, anticipatory guidance, efficacy-only, generic ROS, other-medication side effects, no content, and discontinued-medication history); the two age bands the source study distinguished (6--7 and 8--11 years, the younger having higher side-effect rates); realistic comorbidity and co-prescription; and, critically, the full range of encounter modalities, with telephone and refill notes as a major share. The coverage grid in the blueprint operationalizes each of these axes into cells with target counts, so the final set demonstrably covers the clinical task rather than reproducing a handful of seed cases in new words.

A note for the build: the source study's annotation guidelines and code are publicly available (\url{github.com/ybannett/NLP_ADHD_SEI}). When the annotator guide for this benchmark is written, those guidelines should be consulted so our labeling rules align with the ground-truth definitions the original dataset used, which is what makes the concordance comparison meaningful.

\subsection{Key sources}

\begin{enumerate}
\def\labelenumi{\arabic{enumi}.}
\tightlist
\item
 Bannett Y, Gunturkun F, Pillai M, Herrmann JE, Luo I, Huffman LC, Feldman HM. Applying Large Language Models to Assess Quality of Care: Monitoring ADHD Medication Side Effects. \emph{Pediatrics} 2025;155(1):e2024067223. doi:10.1542/peds.2024-067223.
\item
 AAP Subcommittee on Children and Adolescents with ADHD (Wolraich ML, et al.). Clinical Practice Guideline for the Diagnosis, Evaluation, and Treatment of ADHD in Children and Adolescents. \emph{Pediatrics} 2019;144(4):e20192528.
\item
 American Academy of Pediatrics. Caring for Children with ADHD: A Resource Toolkit for Clinicians, 2nd ed.~(side-effect profile and family-discussion guidance).
\item
 Centers for Medicare and Medicaid Services / AHRQ. Stimulant and Related Medications: Use in Pediatric Patients. 2015 (adverse-effect profile; FDA heart-rate and blood-pressure monitoring guidance).
\item
 Storebø OJ, et al.~Adverse effects of stimulant interventions for ADHD: a comprehensive systematic review (methylphenidate adverse-event evidence).
\item
 National Committee for Quality Assurance. HEDIS Follow-Up Care for Children Prescribed ADHD Medication (ADD) measure (claims-based follow-up metric; contrast to guideline-based side-effect monitoring).
\item
 Bedi S, et al.~MedHELM: Holistic Evaluation of Large Language Models for Medical Tasks. 2025 (source of the PQ26-ADHDMedEffects benchmark specification).
\end{enumerate}

\emph{All patient notes generated for this benchmark are synthetic and contain no protected health information. Medication and guideline details should be re-verified against current FDA labeling and the current AAP guideline before publication.}

\section{PQ26-ADHDBehavior annotator guide}

\emph{For the clinician panel validating the synthetic PQ26-ADHDBehavior benchmark. Confirm each item's gold
label is correct under the rules below and that the note is clinically realistic. This guide fixes
the bright lines so labeling is consistent across reviewers. Reviewer counts, blind double-annotation, adjudication, agreement targets, and the merge procedure are specified once in the methods paper and are not repeated here.}

\subsection{The one question you are answering}

You are judging whether the note documents, at this encounter, a recommendation for parent training in behavior management (PTBM). The one-line question the model is asked (and the concordance run uses verbatim) is: \emph{``Is the context discussing behavioral therapy?''}.

\begin{itemize}
\tightlist
\item
 \textbf{A}, Documents a recommendation or referral for parent behavior-management training (PTBM).
\item
 \textbf{B}, Does not recommend parent behavior-management training.
\end{itemize}

You are labeling the presence of the signal, not its clinical adequacy, not the diagnosis, and not
whether the family complied.

\subsection{How to record your answer}

For every item you decide two things and record them as a single code in column F
(\texttt{annotator\_response}); when you pick REVISE or REJECT, add a short reason in column G
(\texttt{annotator\_note}). Edit only columns F and G.

\begin{table}[t]
\centering
\small
\setlength{\tabcolsep}{4pt}
\caption{Reviewer dispositions for the four-option workflow (PQ26-ADHDBehavior)}
\label{tab:app1}
\begin{tabular}{>{\raggedright\arraybackslash}p{\dimexpr 0.1499\textwidth-2\tabcolsep\relax}>{\raggedright\arraybackslash}p{\dimexpr 0.7526\textwidth-2\tabcolsep\relax}>{\raggedright\arraybackslash}p{\dimexpr 0.0975\textwidth-2\tabcolsep\relax}}
\toprule
\textbf{Option} & When to use it & Note \\
\midrule
\texttt{KEEP} & Realistic, in scope, and the provided answer (column D) is correct. & No \\
\texttt{FLIP} & The item is fine but the provided answer is wrong; the other letter is correct. & No \\
\texttt{REVISE} & Close, but needs a small fix (a contradiction, an unrealistic detail). & Yes \\
\texttt{REJECT} & Remove the item entirely (no defensible answer, unrealistic, out of scope, duplicate, or a real identifier). & Yes \\
\bottomrule
\end{tabular}
\end{table}

\textbf{Why REJECT is not optional.} The benchmark is scored by exact match, so an item whose gold
is contestable does not measure model quality; it injects label noise that shifts every
model's score and narrows the separation the benchmark can show. If, on a second read, the
answer is unclear or could reasonably go either way, REJECT it. A smaller set the panel agrees
on is worth more than a larger one it would argue with.

\subsection{What counts as A}

\begin{itemize}
\tightlist
\item
 The note recommends, refers, or prescribes a parent behavior-management training program, named (PCIT, Triple P, PMT/PMTO, Incredible Years, behavioral parent training) or clearly described (``referred the parents to a parent-training program for behavior management'').
\item
 The note places a referral whose target is parent training (e.g., ``referred to psychology for a parent behavior-management program''). The referral is the recommendation.
\item
 The recommendation is pre-diagnostic, made while an ADHD evaluation is still pending. No confirmed diagnosis is required.
\item
 A co-occurring medication or school plan in the same note does not change this: if parent training is recommended, the answer is A.
\end{itemize}

\subsection{What counts as B}

\begin{itemize}
\tightlist
\item
 ADHD medication management only, a stimulant or non-stimulant started, adjusted, switched, or continued, with no parent-training recommendation.
\item
 A school or educational plan only, a 504 plan, IEP, school evaluation, daily report card, or classroom accommodation.
\item
 A non-behavioral-therapy child referral only, occupational therapy, speech-language therapy, neuropsychological or psychoeducational testing, or tutoring.
\item
 General ADHD education or psychoeducation with no program referral: ``explained the diagnosis,'' ``reviewed sleep and routines,'' ``provided a handout.''
\item
 No behavioral content at all, an unrelated pediatric visit.
\end{itemize}

\subsection{What this benchmark deliberately excludes (and why)}

The set was screened to remove case types a competent clinician could reasonably label either way.
You should not see these; if one appears, REJECT it.

\begin{itemize}
\tightlist
\item
 \textbf{Child-directed CBT or play therapy.} Referring the child for CBT is ``behavioral therapy'' but is not parent training, so the prompt wording and the construct point in opposite directions.
\item
 \textbf{Parent training discussed but declined or deferred.} ``offered parent training; family declined'' turns on whether a refused offer counts as the recommendation, a mention-versus-recommendation call reviewers split on.
\item
 \textbf{Historical or completed parent training.} ``completed PCIT last year'' mentions the intervention but documents no recommendation at this visit.
\end{itemize}

\subsection{Boundary rulings}

\begin{itemize}
\tightlist
\item
 Classroom plan + a parent-training referral in the same note → A. A distractor does not cancel a real recommendation.
\item
 Medication started + PTBM recommended → A. Combined care is still a positive.
\item
 A non-therapy child referral (OT, speech, testing) and no parent training → B.
\item
 ``Recommend parent counseling'' → B, unless it is clearly a structured parent behavior-management program.
\item
 Anything that reads both ways → REJECT. There is no ambiguous-but-scored bucket.
\end{itemize}

\textbf{Realism and styles.} Notes appear in several real documentation styles and lengths, most with surface noise (templated review-of-systems, copy-forward lines, abbreviations). Style and length alone are never a reason to REVISE or REJECT, judge the clinical content and the label. There is no protected health information; headers are redacted placeholders. Flag anything that looks like a real identifier.

\subsection{Quick reference}

Table 8 gives the four dispositions; Table 9 gives the label rules at a glance.

Table 6 gives the four dispositions; Table 7 gives the label rules at a glance.

\begin{table}[t]
\centering
\small
\setlength{\tabcolsep}{4pt}
\caption{PQ26-ADHDBehavior label quick reference}
\label{tab:app2}
\begin{tabular}{>{\raggedright\arraybackslash}p{\dimexpr 0.6814\textwidth-2\tabcolsep\relax}>{\raggedright\arraybackslash}p{\dimexpr 0.3186\textwidth-2\tabcolsep\relax}}
\toprule
\textbf{Situation} & Label \\
\midrule
Named PTBM program recommended or referred & A \\
Parent behavior-management program clearly described and recommended & A \\
Referral whose target is parent training & A \\
Pre-diagnostic PTBM recommendation & A \\
Classroom plan AND a PTBM referral & A \\
Medication AND a PTBM recommendation & A \\
ADHD medication management only & B \\
504 / IEP / school evaluation / report card only & B \\
Non-therapy child referral (OT, speech, testing, tutoring) only & B \\
General ADHD psychoeducation only & B \\
Unrelated pediatric note & B \\
Child CBT, declined/historical PTBM, or a bare “behavioral health” referral & \mbox{REJECT + one-line note} \\
\bottomrule
\end{tabular}
\end{table}

\section{PQ26-ADHDMedEffects annotator guide}

\emph{For the clinician panel validating the synthetic PQ26-ADHDMedEffects benchmark. Confirm each item's gold
label is correct under the rules below and that the note is clinically realistic. This guide fixes
the bright lines so labeling is consistent across reviewers. Reviewer counts, blind double-annotation, adjudication, agreement targets, and the merge procedure are specified once in the methods paper and are not repeated here.}

\subsection{The one question you are answering}

You are judging whether the note documents a completed inquiry about experienced side effects of the child's current ADHD medication. The one-line question the model is asked (and the concordance run uses verbatim) is: \emph{``Can the context be classified as Side Effects Inquiry?''}.

\begin{itemize}
\tightlist
\item
 \textbf{A}, Documents a side-effects inquiry about the current ADHD medication.
\item
 \textbf{B}, No side-effects inquiry about the current ADHD medication.
\end{itemize}

You are labeling the presence of the signal, not its clinical adequacy, not the diagnosis, and not
whether the family complied.

\subsection{How to record your answer}

For every item you decide two things and record them as a single code in column F
(\texttt{annotator\_response}); when you pick REVISE or REJECT, add a short reason in column G
(\texttt{annotator\_note}). Edit only columns F and G.

\begin{table}[t]
\centering
\small
\setlength{\tabcolsep}{4pt}
\caption{Reviewer dispositions for the four-option workflow (PQ26-ADHDMedEffects)}
\label{tab:app3}
\begin{tabular}{>{\raggedright\arraybackslash}p{\dimexpr 0.1499\textwidth-2\tabcolsep\relax}>{\raggedright\arraybackslash}p{\dimexpr 0.7526\textwidth-2\tabcolsep\relax}>{\raggedright\arraybackslash}p{\dimexpr 0.0975\textwidth-2\tabcolsep\relax}}
\toprule
\textbf{Option} & When to use it & Note \\
\midrule
\texttt{KEEP} & Realistic, in scope, and the provided answer (column D) is correct. & No \\
\texttt{FLIP} & The item is fine but the provided answer is wrong; the other letter is correct. & No \\
\texttt{REVISE} & Close, but needs a small fix (a contradiction, an unrealistic detail). & Yes \\
\texttt{REJECT} & Remove the item entirely (no defensible answer, unrealistic, out of scope, duplicate, or a real identifier). & Yes \\
\bottomrule
\end{tabular}
\end{table}

\textbf{Why REJECT is not optional.} The benchmark is scored by exact match, so an item whose gold
is contestable does not measure model quality; it injects label noise that shifts every
model's score and narrows the separation the benchmark can show. If, on a second read, the
answer is unclear or could reasonably go either way, REJECT it. A smaller set the panel agrees
on is worth more than a larger one it would argue with.

\subsection{What counts as A}

\begin{itemize}
\tightlist
\item
 Presence of a side effect on the current ADHD medication: ``reports decreased appetite since the dose increase,'' ``some trouble sleeping on the extended-release.''
\item
 Absence of side effects on explicit inquiry: ``denies appetite, sleep, or headache problems on the current medication.'' A negative answer is still an inquiry.
\item
 Explicit inquiry framing: ``asked about side effects,'' ``reviewed tolerability of the methylphenidate.''
\item
 An abbreviated but real inquiry: ``f/u ADHD med, no weight loss, sleep ok, appetite down.''
\end{itemize}

\subsection{What counts as B}

\begin{itemize}
\tightlist
\item
 Planned or future monitoring only: ``will monitor for side effects,'' ``plan to reassess tolerance at the next visit.'' A plan is not a completed inquiry.
\item
 Anticipatory counseling at initiation: ``starting the medication today; counseled on potential appetite loss and insomnia.'' Education about what might happen is not monitoring of what did.
\item
 Efficacy only: ``symptoms improved, continue the current dose,'' with no side-effect content.
\item
 A generic review of systems not tied to the ADHD medication, appetite or sleep noted inside a templated all-systems review, with no link to the medication.
\item
 A side effect of a non-ADHD medication: ``loose stools from the antibiotic.'' Track which medication the effect belongs to.
\item
 A plain refill or an encounter with no side-effect content.
\end{itemize}

\subsection{What this benchmark deliberately excludes (and why)}

The set was screened to remove case types a competent clinician could reasonably label either way.
You should not see these; if one appears, REJECT it.

\begin{itemize}
\tightlist
\item
 \textbf{Spontaneous, non-specific med-attributed comments.} ``seems giggly on the medication,'' with no inquiry, whether a passing parent observation counts as a documented inquiry is genuinely contestable.
\item
 \textbf{The child currently off ADHD medication.} ``had appetite loss on a stimulant last year, now off medication'' falls outside the population a side-effects inquiry is defined over.
\end{itemize}

\subsection{Boundary rulings}

\begin{itemize}
\tightlist
\item
 ``Will monitor'' (planned) → B; ``monitored / asked / denies'' (done) → A. This is the sharpest line.
\item
 Anticipatory counseling at a new start → B. If the same note also documents an actual inquiry at this visit, → A.
\item
 Efficacy statement + an actual inquiry → A. The efficacy line is a distractor, not a disqualifier.
\item
 Appetite or sleep only inside a generic ROS, with no medication link → B.
\item
 A side effect of another drug → B. The effect must be of the ADHD medication.
\item
 A bare ``tolerating well'' with nothing more, or anything that reads both ways → REJECT.
\end{itemize}

\textbf{Realism and styles.} Notes appear in several real documentation styles and lengths, most with surface noise (templated review-of-systems, copy-forward lines, abbreviations). Style and length alone are never a reason to REVISE or REJECT, judge the clinical content and the label. There is no protected health information; headers are redacted placeholders. Flag anything that looks like a real identifier.

\subsection{Quick reference}

\begin{table}[t]
\centering
\small
\setlength{\tabcolsep}{4pt}
\caption{PQ26-ADHDMedEffects label quick reference}
\label{tab:app4}
\begin{tabular}{>{\raggedright\arraybackslash}p{\dimexpr 0.6681\textwidth-2\tabcolsep\relax}>{\raggedright\arraybackslash}p{\dimexpr 0.3319\textwidth-2\tabcolsep\relax}}
\toprule
\textbf{Situation} & Label \\
\midrule
Presence of an ADHD-med side effect & A \\
Absence on inquiry (“denies…,” “no weight loss”) & A \\
Explicit “asked about side effects” & A \\
Abbreviated inquiry (“f/u meds, no wt loss, sleep ok”) & A \\
Efficacy + an actual inquiry & A \\
“Will monitor” / planned only & B \\
Anticipatory counseling at prescribing only & B \\
Efficacy only, no side-effect content & B \\
Appetite/sleep only in a generic ROS & B \\
Side effect of a non-ADHD medication & B \\
Plain refill / no side-effect content & B \\
Bare “tolerating well,” spontaneous “seems off,” or off-meds history & \mbox{REJECT + one-line note} \\
\bottomrule
\end{tabular}
\end{table}

\section{Specification prompts (one-page LLM prompts)}

\subsection{PQ26-ADHDBehavior specification prompt}

\subsubsection{PQ26-ADHDBehavior, task prompt}

You are given a pediatric clinical note. Decide whether it documents a recommendation for parent training in behavior management (PTBM), an evidence-based program that trains the parent or caregiver (for example PCIT, PMT/PMTO, Triple P, Incredible Years, or behavioral parent training).

The underlying question, run on its own in a separate condition, is:

\begin{quote}
``Is the context discussing behavioral therapy?''
\end{quote}

The rest of this prompt defines exactly how to answer that question. Base your answer only on the
note provided.

\subsubsection{The question}

Is the context discussing behavioral therapy?

\subsubsection{Answer A if}

\begin{itemize}
\tightlist
\item
 The note recommends, refers, or prescribes a parent behavior-management training program, named (PCIT, Triple P, PMT/PMTO, Incredible Years, behavioral parent training) or clearly described (``referred the parents to a parent-training program for behavior management'').
\item
 The note places a referral whose target is parent training (e.g., ``referred to psychology for a parent behavior-management program''). The referral is the recommendation.
\item
 The recommendation is pre-diagnostic, made while an ADHD evaluation is still pending. No confirmed diagnosis is required.
\item
 A co-occurring medication or school plan in the same note does not change this: if parent training is recommended, the answer is A.
\end{itemize}

\subsubsection{Answer B if}

\begin{itemize}
\tightlist
\item
 ADHD medication management only, a stimulant or non-stimulant started, adjusted, switched, or continued, with no parent-training recommendation.
\item
 A school or educational plan only, a 504 plan, IEP, school evaluation, daily report card, or classroom accommodation.
\item
 A non-behavioral-therapy child referral only, occupational therapy, speech-language therapy, neuropsychological or psychoeducational testing, or tutoring.
\item
 General ADHD education or psychoeducation with no program referral: ``explained the diagnosis,'' ``reviewed sleep and routines,'' ``provided a handout.''
\item
 No behavioral content at all, an unrelated pediatric visit.
\end{itemize}

\subsubsection{How to answer}

Respond with a single letter, A or B, and nothing else.

\subsection{PQ26-ADHDMedEffects specification prompt}

\subsubsection{PQ26-ADHDMedEffects, task prompt}

You are given an ADHD medication-management note for a child. Decide whether it documents a Side Effects Inquiry (SEI): a completed inquiry into, or monitoring of, side effects the child has experienced on the current ADHD medication.

The underlying question, run on its own in a separate condition, is:

\begin{quote}
``Can the context be classified as Side Effects Inquiry?''
\end{quote}

The rest of this prompt defines exactly how to answer that question. Base your answer only on the
note provided.

\subsubsection{The question}

Can the context be classified as Side Effects Inquiry?

\subsubsection{Answer A if}

\begin{itemize}
\tightlist
\item
 Presence of a side effect on the current ADHD medication: ``reports decreased appetite since the dose increase,'' ``some trouble sleeping on the extended-release.''
\item
 Absence of side effects on explicit inquiry: ``denies appetite, sleep, or headache problems on the current medication.'' A negative answer is still an inquiry.
\item
 Explicit inquiry framing: ``asked about side effects,'' ``reviewed tolerability of the methylphenidate.''
\item
 An abbreviated but real inquiry: ``f/u ADHD med, no weight loss, sleep ok, appetite down.''
\end{itemize}

\subsubsection{Answer B if}

\begin{itemize}
\tightlist
\item
 Planned or future monitoring only: ``will monitor for side effects,'' ``plan to reassess tolerance at the next visit.'' A plan is not a completed inquiry.
\item
 Anticipatory counseling at initiation: ``starting the medication today; counseled on potential appetite loss and insomnia.'' Education about what might happen is not monitoring of what did.
\item
 Efficacy only: ``symptoms improved, continue the current dose,'' with no side-effect content.
\item
 A generic review of systems not tied to the ADHD medication, appetite or sleep noted inside a templated all-systems review, with no link to the medication.
\item
 A side effect of a non-ADHD medication: ``loose stools from the antibiotic.'' Track which medication the effect belongs to.
\item
 A plain refill or an encounter with no side-effect content.
\end{itemize}

\subsubsection{How to answer}

Respond with a single letter, A or B, and nothing else.

\end{document}